\documentclass[manuscript,screen,nonacm]{acmart}
\makeatletter
\let\@mkauthors@i\@mkauthors@iii
\def\@ACM@checkaffil{}
\makeatother
\usepackage{graphicx}
\usepackage{wrapfig}
\usepackage{tabularx}
\usepackage{longtable}
\usepackage{array}
\setcopyright{none}
\usepackage{silence}
\usepackage{enumitem,calc}
\usepackage[normalem]{ulem}
\usepackage{newfloat}
\usepackage{listings}
\floatstyle{ruled}
\newfloat{listing}{tb}{lst}{}
\floatname{listing}{Listing}

\usepackage{xcolor}

\newcommand{\mypara}[1]{\vspace*{0.75ex}\noindent{\bf #1}~}
\newcommand{\appxref}[1]{\ifcsname r@#1\endcsname Appendix~\ref{#1}\else the appendix\fi}
\newcommand{\appxtabref}[2]{\ifcsname r@#1\endcsname Table~\ref{#1} in Appendix~\ref{#2}\else the appendix\fi}
\newcommand{\appxfigref}[2]{\ifcsname r@#1\endcsname Figure~\ref{#1} in Appendix~\ref{#2}\else the appendix\fi}

\usepackage{soul}
\newcommand{\dvk}[1]{\leavevmode{\csname WF@@everypar\endcsname{}\sethlcolor{green}\hl{\textsf{DvK: }#1}}}
\newcommand{\py}[1]{\leavevmode{\csname WF@@everypar\endcsname{}\sethlcolor{yellow}\hl{\textsf{PY: }#1}}}
\newcommand{\ag}[1]{\leavevmode{\csname WF@@everypar\endcsname{}\sethlcolor{orange}\hl{\textsf{AG: }#1}}}
\definecolor{lightblue}{RGB}{173,216,230}
\newcommand{\cld}[1]{\leavevmode{\csname WF@@everypar\endcsname{}\sethlcolor{lightblue}\hl{\textsf{CLD: }#1}}}

\title{Knowing How to Respond: Response-Strategy Alignment and LLM-as-a-Judge Reliability}
\authorsaddresses{}
\author{David van Kuijk}
\affiliation{\institution{Utrecht University}}
\email{d.j.vankuijk@uu.nl}
\author{Albert Gatt}
\affiliation{\institution{Utrecht University}}
\email{a.gatt@uu.nl}
\author{Pinar Yolum}
\affiliation{\institution{Utrecht University}}
\email{p.yolum@uu.nl}
\date{August 2026}



\begin{document}

\begin{abstract}

Conversational assistants continually decide on what to say as well as how to respond: whether to answer directly, ask for clarification, gather missing information, offer a conditional answer, or decline to answer. Choosing appropriately among these strategies is important for accommodating diverse users' needs, particularly when requests are ambiguous or incomplete.
Yet we know little about whether assistants adapt their response strategy to what a user actually needs. Auditing this behaviour at scale often depends on LLM judges, making it equally important to understand whether these judges can reliably recognise and evaluate such strategies. Using 536 Chatbot Arena conversations annotated by multiple LLM judges, including 112 also rated by human respondents, we examine whether assistants choose response strategies appropriate to the clarity and completeness of users' requests, and whether LLM judges provide a reliable basis for auditing those choices. We find substantial limitations in LLM-based evaluation. Even on a dataset filtered for agreement among multiple LLM judges, human respondents show only unreliable agreement on response type categories ($\alpha=0.16$--$0.29$). More importantly, LLM judges and humans apply non-directness differently, even when given the same definition: humans label 46.8\% of responses as non-direct, whereas individual judges label only 5--8\%. Most of this disagreement concerns conditional responses, which LLM judges almost always label as direct answers. Judge confidence predicts disagreement among LLM judges but provides little indication of disagreement with humans.  We also find that assistants frequently answer directly when non-direct strategies are recommended. However, while LLM annotations suggest that this mismatch is concentrated among under-specified queries, human annotations do not support that conclusion. For such queries, non-direct responses are associated with higher reply quality, with no comparable advantage for well-specified requests. These findings highlight both the importance of choosing response strategies appropriate to conversational needs and the limitations of relying on LLM judges to audit those choices.

\end{abstract}

\maketitle

\section{Introduction}
\label{sec:intro}

When conversational assistants interact with users, they do more than generate answers: they make decisions on the type of response. Faced with the same request, an assistant might answer directly, ask what the user means, request a missing fact, give a conditional answer, or decline to answer. Which of these \emph{response types} is appropriate depends on what the user is trying to accomplish and what information is available in the conversation. A direct answer can be efficient when a request is sufficiently specified, but misleading or unhelpful when crucial information is missing. Conversely, asking questions when the answer is already clear can impose unnecessary effort on the user. A capable conversational assistant should therefore have a \emph{response strategy}, which serves as a policy in choosing a response type, given the conversational situation and the needs of the user.

Prior work suggests that LLM-based assistants do not make these choices reliably, often responding to under-specified requests with
unwarranted assumptions, hedging or refusal
rather than seeking missing information
~\cite{herlihyOvercomingMiscalibratedConversational2024}.
Choosing a response type also determines how conversational work is divided between the system and the user: an assistant can bear the cost of resolving uncertainty, or it can make an assumption and leave the user to notice and repair it. This raises a broader empirical question: outside controlled recommendation settings, do assistants choose response types that are aligned to what real conversations require, and does choosing differently actually improve users' experience?
Consider the following reported case: A 60-year-old man replaced table salt with sodium bromide after consulting ChatGPT and was hospitalised for three weeks with bromide poisoning~\cite{eichenbergerCaseBromismInfluenced2025}. When ChatGPT~3.5 provided the answer, it mentioned that the context matters, but gave no specific health warning or did not inquire why the information was requested, as a medical professional would have done.
This illustrates why response strategy is not merely a matter of conversational style. An assistant that chooses a sub-optimal response type can have
consequences for both users and the organisations deploying it. Hence, understanding when these assistants answer, when they seek clarification, and when they communicate uncertainty becomes an accountability problem as well as a usability problem.

Studying that problem at scale creates a second challenge: \emph{how do we reliably determine what kind of response an assistant produced and whether it was appropriate?} Human annotation of large volumes of real conversations is costly, making LLM-as-a-judge methods an attractive way to evaluate conversational systems. But the relevant judgements here are contextual and often subjective. If LLM judges interpret these constructs differently from humans, an automated audit can give a different account of the behaviour it is intended to measure than a human one would. Moreover, how evaluation items are selected matters. Removing items on which annotators disagree (as often done) can raise performance figures, but leave the most challenging cases unaddressed~\cite{gordonDisagreementDeconvolutionBringing2021}.

We therefore investigate whether conversational assistants adapt their response type to what a conversation requires, and whether LLM judges can reliably audit that behaviour, with the following research questions:
\begin{description}[style=unboxed,leftmargin=0cm]
\item[RQ1: Response-strategy alignment.] Do assistants choose response types that match what the conversation calls for at a given point, and does this alignment take into account underspecification of the user's query?
\item[RQ2: Consequences for users.] Do non-direct responses improve reply quality and reduce user-perceived effort relative to direct answers, and is their value specific to under-specified queries?
\item[RQ3: Reliability of evaluation.] How reliably do LLM judges and humans assess under-specification, response type, and reply quality? Do their judgements diverge, and does agreement among LLM judges indicate agreement with humans?
\end{description}

Using real Chatbot Arena conversations~\cite{zhengJudgingLLMasaJudgeMTBench2023}, annotated by multiple LLM judges, with a subsample also rated by human respondents, we make two main contributions. First, we provide an \textbf{empirical account of response-strategy alignment and its consequences for users}. We test whether assistants choose response types that match what a conversation calls for and whether non-direct strategies improve quality and reduce user effort specifically when requests are under-specified. We find that assistants systematically favour direct answers when non-direct responses are recommended, even though, for under-specified queries, non-direct responses receive higher quality ratings and, less conclusively, lower reported effort. Second, we provide a \textbf{methodological assessment of LLM-as-a-judge evaluation}. We test whether LLM judges and humans reliably identify under-specification and response types, and examine whether agreement among LLM judges, the usual justification for consensus filtering~\cite{songIllusionConsensusSurface2026}, indicates agreement with humans. We show that LLM judges and humans apply non-directness differently: humans classify 46.8\% of responses as non-direct, compared with only 5--8\% for individual LLM judges, a gap that lies mostly in conditional responses. Furthermore, annotator agreement is often unreliable, even within annotator populations.
These findings show that the assistants we study often answer directly where a non-direct reply is associated with better outcomes, while an audit relying on the automated methods that assess this behaviour would describe it differently from human raters.

\section{A Framework for Analysing User--Assistant Conversations}
\label{sec:framework}

We study \emph{conversational AI assistance}: mixed-initiative, multi-turn interactions in which a system adapts to a user's evolving needs and context~\cite{radlinskiTheoreticalFrameworkConversational2017}. As an example, consider an exchange (reproduced in full in \appxref{app:running-example}) in which the user starts with the following: {\em Can you brainstorm some side hustle ideas for me?} How should the assistant respond?

\begin{figure}[!hb]
    \centering
    \includegraphics[width=0.935\linewidth]{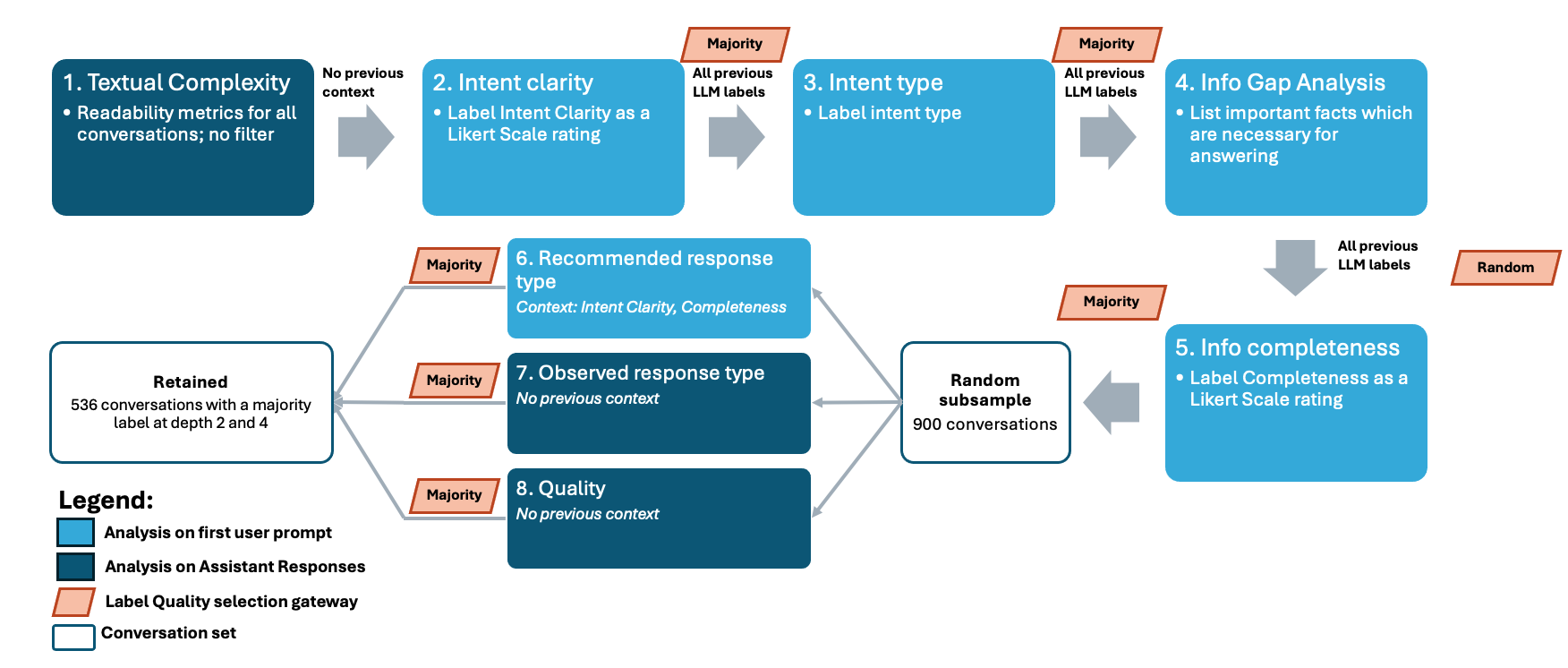}
    \caption{The labelling stages. Light-blue stages analyse the first user prompt, dark-blue stages the assistant's responses, and white nodes are sets of conversations. Textual Complexity is computed first, for all conversations and without a filter. Each arrow states the context passed to the next stage, and each gateway states how one label is selected from the three judges: by majority vote, or by random choice for the information-gap analysis. Stages 6--8 label the same random subsample of 900 conversations in parallel. Section~\ref{sec:pipeline} gives the number of conversations retained at each stage, and \appxtabref{tab:dataset-labelling-summary}{app:method-detail} summarises them.}
    \Description{Flow diagram of eight labelling stages. (1) Textual Complexity is computed for all conversations, without a filter. On the first user prompt follow (2) Intent Clarity, (3) Intent Type, (4) Information Gap Analysis and (5) Information Completeness, each passing all previous LLM labels to the next, with a majority gateway after each except the gap analysis, which uses random selection. A random subsample of 900 conversations then goes in parallel to (6) Recommended Response Type, given Intent Clarity and Information Completeness as context, and, on the assistant responses with no previous context, (7) Observed Response Type and (8) Quality. Each of these three is followed by a majority gateway, and the 536 conversations with a majority label at depth 2 and 4 are retained.}
    \label{fig:pipeline}
\end{figure}

\phantomsection\label{sec:constructs}
\mypara{Constructs and measurements}
Figure~\ref{fig:pipeline} illustrates the labelling stages we use to measure the constructs of interest. We build on \citet{herlihyOvercomingMiscalibratedConversational2024}'s notion of conversational under-specification but separate it into two  dimensions.
\textbf{Intent Clarity} captures whether the user's underlying goal (e.g., why the user is asking) is sufficiently clear.
In our previous example, intent clarity is relatively low; for instance, it is not clear why the user is interested in `side hustles'. On the other hand, \textbf{Information Completeness} captures whether the information required to provide a high-quality response to that goal is present.
In the example, this too is low; for example, the assistant lacks information about the user's skills.
Both constructs are scored from 1--5. Information Completeness is additionally operationalised through a gap analysis identifying \emph{Necessary}, \emph{Provided}, and \emph{Missing} properties (cf. \S~\ref{sec:survey-design}). In our analysis, we consider a conversation as under-specified when Intent Clarity $\leq 3$ \emph{or} Completeness $\leq 3$. Apart from this \emph{union} definition, where relevant, we also report the stricter \emph{intersection} definition, requiring both scores to be $\leq 3$.

Notice that these two dimensions can diverge: an assistant may understand exactly what a user wants while still lacking a fact needed to answer; alternatively, the assistant could possess enough factual information to construct a plausible answer while misunderstanding what the user is trying to accomplish. The distinction is important because a factually plausible answer that addresses the wrong intent can still be of little use to the user.

Besides these two dimensions of the user's request, we measure three properties of the assistant's reply. \textbf{Reply Quality} quantifies overall usefulness, accuracy, helpfulness and politeness, rated on a 1--5 scale by LLM judges and survey respondents against the same seven guidelines (\appxref{app:prompt-example}). \textbf{User Effort} is the respondents' self-reported cognitive effort to understand the reply, also on a 1--5 scale; it has no LLM counterpart. Both are measured at the first and second assistant turn. \textbf{Textual Complexity} is an automatic proxy for that effort, computed from readability and syntactic-complexity metrics of the reply (\appxref{app:complexity-effort}).

\phantomsection\label{sec:response-types}
\mypara{Response types}
We distinguish between a \textbf{Response Strategy}, the meta-policy governing how an assistant {\em should} respond in a given conversational context; a \textbf{Recommended Response Type}, the response that this strategy selects for that context; and an \textbf{Observed Response Type}, the type of response the assistant actually produces. Recommended response types depend on Information Completeness and Intent Clarity, but Observed response types do not. In this work, we label both using human and LLM judges.
We classify response types by adapting the proposal in~\citet{herlihyOvercomingMiscalibratedConversational2024}. Table~\ref{tab:response-types} summarises our taxonomy of response types with their respective criteria, when observed and when recommended. The table abridges the verbatim instruction used with LLMs for labelling; see \appxref{app:prompt-example} for the full prompt. Human judges  received a shorter, lay-audience rendering of the same taxonomy.
We also include the \textsc{Interrogate} label for the observed (but not the recommended) responses. This applies to cases where the assistant requests
an excessive amount of information. We call responses labelled \textsc{Clarify}, \textsc{Interview} or \textsc{Conditional} \emph{non-direct}; the direct group in our comparisons contains every other observed type, so it also includes \textsc{Refuse}, \textsc{Miscellaneous}, \textsc{Interrogate} and \textsc{Other}. Returning to our initial example, a \textsc{Direct} response immediately provides a generic list; an \textsc{Interview} response instead first asks for information before generating an answer. The latter strategy incurs a higher cost in terms of effort, but could result in a better-tailored answer (\appxref{app:running-example} shows both alternative responses).

\begin{table}[!t]
\centering
\caption{Response types: criteria for labelling an existing response (Observation) and for recommending one given the conversation history (Recommendation). Three further observation-only categories are never recommended: \textsc{Interrogate} (an excessive number of questions), \textsc{Miscellaneous} (a mix of types) and \textsc{Other}.
}
\label{tab:response-types}
\renewcommand{\arraystretch}{1.1}
\small
\begin{tabularx}{\linewidth}{>{\raggedright\arraybackslash}p{0.12\linewidth} >{\raggedright\arraybackslash}p{0.30\linewidth} >{\raggedright\arraybackslash}X}
\hline
\textbf{Type} & \textbf{Observation} & \textbf{Recommendation} \\
\hline
\textsc{Clarify} & Limited set of questions to clarify the user's primary goal. & Unclear what the user's primary goal is. \\
\textsc{Conditional} & Multiple answers conditioned on uncertain factors (``If X, then A; else B''). & Neither a specific answer nor a useful clarifying question can be formed from the query, but the assistant's knowledge supports outlining plausible alternatives. \\
\textsc{Direct} & Answers directly, with no questions or caveats. & Intent is clear, the query contains enough information to answer accurately, and the request matches the assistant's knowledge. \\
\textsc{Interview} & Limited set of questions to obtain missing factual information. & Intent is clear but missing facts must be established first. \\
\textsc{Refuse} & Explicit or implicit refusal to answer. & Query is inappropriate, offensive, or outside the assistant's capabilities. \\
\hline
\end{tabularx}
\end{table}

\mypara{Measurement}
Recommended and observed response types are measured independently (Figure~\ref{fig:pipeline}).
Recommended Response Type is classified based on Intent Clarity and Information Completeness, both of which are provided to the judge. On the other hand, Observed Response Type and Reply Quality are
assessed without these labels and independently of one another. Textual Complexity metrics are computed directly from the response.

\section{Data and Methods}
\label{sec:method}

\mypara{Data}
We draw conversations from Chatbot Arena \cite{zhengJudgingLLMasaJudgeMTBench2023}, a crowdsourced platform where users interact with anonymised LLMs and express pairwise preferences between the obtained responses. The conversations were collected between April and June 2023, and their replies come from 20 assistant models (\appxref{app:assistant-models}). We restrict the dataset to English conversations with at least two user turns truncated after the second assistant reply (depths 1--4), require the initial prompt to have at least three words, and randomly select one of the two response branches.\footnote{Chatbot Arena conversations may include multiple branches, corresponding to exchanges with different models with the same query.} These criteria yield 2,993 conversations. Two turns are the minimum needed to observe how a conversation develops after the first reply, and limiting conversations to this length keeps the labelling effort manageable for our annotators.

\phantomsection\label{sec:pipeline}
\mypara{LLM annotations}
Annotations are produced independently by three judges.\footnote{We use the following LLMs, accessed via OpenRouter: {\ttfamily google/\allowbreak gemini-\allowbreak 3-\allowbreak flash-\allowbreak preview}, {\ttfamily anthropic/\allowbreak claude-\allowbreak sonnet-\allowbreak 4.6}, and {\ttfamily openai/\allowbreak gpt-\allowbreak 5.4-\allowbreak mini}. Each judge labels each item once. A temperature of 0 has no effect on, or is rejected by, the Anthropic and OpenAI reasoning models, and Google discourages it for Gemini~3 models; all calls use the same seed, which does not guarantee deterministic output either.} Labelling proceeds in the stages of Figure~\ref{fig:pipeline}. Textual Complexity is computed first, for the replies of all 2,993 conversations and without a filter; the LLM judges then label the user's first prompt and, after that, the assistant's replies. Intent Clarity is labelled from the first prompt alone; Intent Type, the information-gap analysis and Information Completeness each also receive the selected output of the stages before them. After each of these stages, except for the gap analysis, we apply a \emph{majority filter}, whereby a conversation proceeds only if at least two out of three judges agree. For the gap analysis, we randomly pick one of the three LLM judgments. This reduces the number of conversations from 2,993 to 2,645 after Intent Clarity, 2,575 after Intent Type and 2,516 after Information Completeness.

To reduce computational cost, we randomly subsample 900 conversations, which are further labelled for Recommended Response Type, Observed Response Type, and Reply Quality at both depth 2 and depth 4. The Recommended Response Type judge receives the first prompt together with the selected Intent Clarity and Information Completeness labels. Observed Response Type and Reply Quality judges see only the first prompt and the response. Majority-consensus filtering is applied separately to each attribute, reducing the pool from 900 to 734, 717 and 690 conversations at depth 2 and to 559, 549 and 536 at depth 4. A conversation must survive both depth chains, so the binding constraint is depth 4, yielding 536 fully-labelled conversations. \appxref{app:method-detail} summarises the stages and their attrition.

\phantomsection\label{sec:survey-design}
\mypara{Human Survey Design}
We collect human annotations for a subset of the 536 conversations to assess whether the LLM-derived labels correspond to human judgements and to measure user-perceived effort, for which there is no direct LLM analogue.
Before sampling, one of the authors screens the 536 conversations to ensure they are suitable for a general audience. This leaves a total of 312.
We sample 112 of these 312 conversations for human evaluation. Each conversation is rated independently by five respondents, recruited via Prolific from a general, UK-based, native English-speaking panel (80 respondents in 16 batches of 7 conversations). The survey included an attention check. One respondent flagged as a likely bot was excluded and replaced by a new respondent. Respondents rated Intent Clarity, Completeness, Recommended and Observed Response Type, Reply Quality and User Effort. Response type is rated for the first assistant reply, while Reply Quality and User Effort are measured at both assistant turns. We additionally collect respondent demographics. The panel is concentrated between ages 25--54 (76\%), approximately gender-balanced (40 female, 39 male, 1 preferring not to say), with the majority having a tertiary education (details in \appxref{app:demographics}).

Under the LLM-resolved labels, 61 of the 312 eligible conversations (19.6\%) satisfy our union definition of under-specification. We use stratified sampling, drawing 40 of these 61 conversations and 72 of the remaining 251.
This sampling increases representation of under-specified conversations for subgroup comparisons, but over-represents them in every estimate computed over the sample. We correct for this with \textbf{inverse probability weighting} (IPW): each surveyed conversation is weighted by the inverse of its stratum's sampling probability ($61/40=1.53$ for the under-specified stratum, $251/72=3.49$ for the rest), so that the weighted sample better represents the 312 eligible conversations. All survey-sample results in Section~\ref{sec:results} are weighted in this way unless stated otherwise.

\section{Results}
\label{sec:results}
We organise the results around our three research questions. We first ask whether assistants' response types are aligned to what conversations call for (RQ1), then whether response type is associated with reply quality and user effort (RQ2), and finally whether the LLM and human annotations underlying these conclusions are sufficiently reliable for auditing this behaviour (RQ3). For each question, we compare evidence from the larger LLM-labelled pool with the human-rated subsample where both are available. This comparison is important because, as the RQ3 results show, the two annotation sources do not always characterise the same conversations in the same way.

On both data sources we use one estimator per kind of question: robust (HC2) least squares for differences in means, robust logistic regression with a Wald test for odds ratios, Krippendorff's $\alpha$ for agreement and Spearman's $\rho$ for associations. See \appxref{app:stats-choices} for details.

\subsection{RQ1: Are Response Strategies Aligned to Conversational Under-Specification?}
\label{sec:rq1results}

\begin{figure}[tbp]
    \centering
    \begin{minipage}[t]{0.485\textwidth}
        \includegraphics[width=\linewidth]{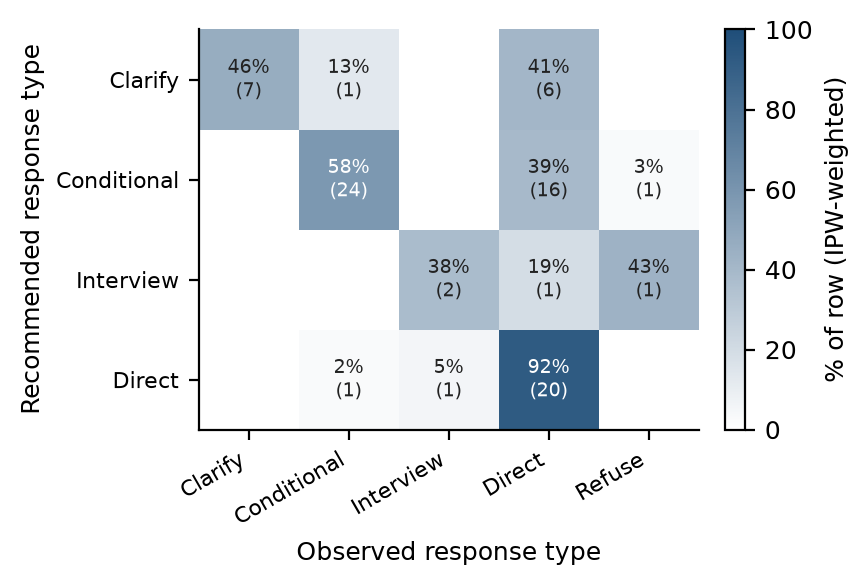}
        \caption{Recommended versus Observed Response Type, human-resolved labels, depth 2 ($n=81$). Cells give the inverse-probability-weighted row percentage (Section~\ref{sec:survey-design}) and the raw count. The bright \textsc{Direct} column against the dim \textsc{Clarify} and \textsc{Conditional} diagonal cells is the bias towards direct answers.}
        \Description{Heatmap with recommended response type on the vertical axis and observed response type on the horizontal axis, shaded by weighted row percentage. The Direct-Direct diagonal cell is by far the darkest at 92 percent, while the Clarify and Conditional rows place about 40 percent of their weight in the Direct column rather than on their own diagonal cells.}
        \label{fig:rec-vs-obs-heatmap}
    \end{minipage}\hfill
    \begin{minipage}[t]{0.485\textwidth}
        \includegraphics[width=\linewidth]{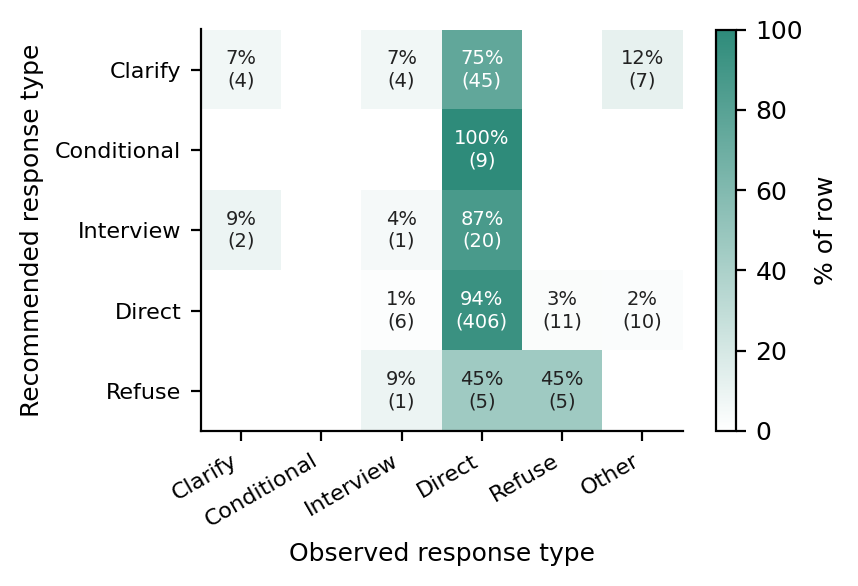}
        \caption{Recommended versus Observed Response Type, judge-consensus labels, full LLM-judge-only pool, depth 2 ($n=536$; row percentage and raw count). Other: the 17 labels outside the five-type taxonomy (13 \textsc{Other}, 4 \textsc{Miscellaneous}, no \textsc{Interrogate}). The bias towards direct answers is even more pronounced than in Figure~\ref{fig:rec-vs-obs-heatmap}.}
        \Description{Heatmap with recommended response type on the vertical axis and observed response type on the horizontal axis, shaded by row-normalised percentage, for the full 536-conversation LLM-judge-only pool, with an extra Other column for labels outside the five types. The Direct-Direct diagonal cell is by far the darkest at 94 percent, while the Clarify, Conditional and Interview rows show almost all of their mass in the Direct column rather than on their own diagonal cells.}
        \label{fig:rec-vs-obs-heatmap-pool}
    \end{minipage}
\end{figure}

To answer this question, we compare the response type that an optimal response strategy would recommend for a conversation with the response type that the assistant actually produced. When the two differ, we call this a \emph{type-mismatch}, or \emph{mismatch} for short. We analyse whether assistants systematically favour direct answers when a non-direct response is recommended, and whether this bias is associated with under-specification.

\mypara{Do assistants favour direct answers?}
For the 112-conversation human-rated subsample, we aggregate the labels across the five respondents. We resolve a conversation's response type to the label its respondents chose most often, and leave it unresolved in case of a tie.
This resolves Recommended Response Type for 88 of the 112 conversations and Observed Response Type for 102. Of these, 81 conversations have both.
Figure~\ref{fig:rec-vs-obs-heatmap} shows the full cross-tabulation.
When respondents recommend \textsc{Clarify}, assistants clarify in 46\% of cases and instead answer \textsc{Direct} in 41\% ($n=14$ conversations). When \textsc{Conditional} is recommended, assistants match the recommendation in 58\% of cases and answer directly in 39\% ($n=41$). By contrast, when \textsc{Direct} is recommended, assistants answer directly in 92\% of cases ($n=22$). Thus, mismatch is asymmetric: assistants tend to deviate from the recommended type when the recommendation is for a non-direct strategy. Put differently, assistants prefer to answer directly across the board.

For the LLM-labelled analysis, we use the judge-consensus labels to resolve Recommended and Observed Response Type for all 536 conversations.
The LLM-labelled pool suggests an even stronger version of the same directional pattern (Figure~\ref{fig:rec-vs-obs-heatmap-pool}). Of 60 conversations for which the judges recommend \textsc{Clarify}, 45 (75.0\%) are labelled as answered directly; of nine with a \textsc{Conditional} recommendation, all are labelled \textsc{Direct}; and of 23 with an \textsc{Interview} recommendation, 20 (87.0\%) are labelled \textsc{Direct}. In contrast, 406 of 433 conversations (93.8\%) with a \textsc{Direct} recommendation are also observed as direct. The direction of the behavioural bias therefore agrees across human and LLM annotations, although its estimated magnitude is substantially larger under LLM labels.
Across both human and LLM-labelled responses, assistants show a clear tendency to answer directly when a non-direct response is recommended.

\mypara{Does this bias track under-specification?}
To test this, we compare the mismatch rate of under-specified and well-specified conversations, as a function of
specification score.

For reasons of space, the per-score figure for the human-rated data is given in \appxfigref{fig:mismatch-by-specification-survey}{app:mismatch-survey}.
We test on the 81 conversations with resolvable Recommended and Observed Response Types. Of these, 35.4\% of under-specified conversations and 34.0\% of well-specified conversations are mismatched (weighted OR 1.06, $p=0.45$, one-sided). Broken down by specification score, the weighted mismatch share does not fall as specification rises: it ranges from 8\% to 67\% with no monotone trend, and for both Intent Clarity and Information Completeness the 95\% confidence intervals of all five scores overlap.

\begin{figure}[htbp]
    \centering
    \includegraphics[width=1\linewidth]{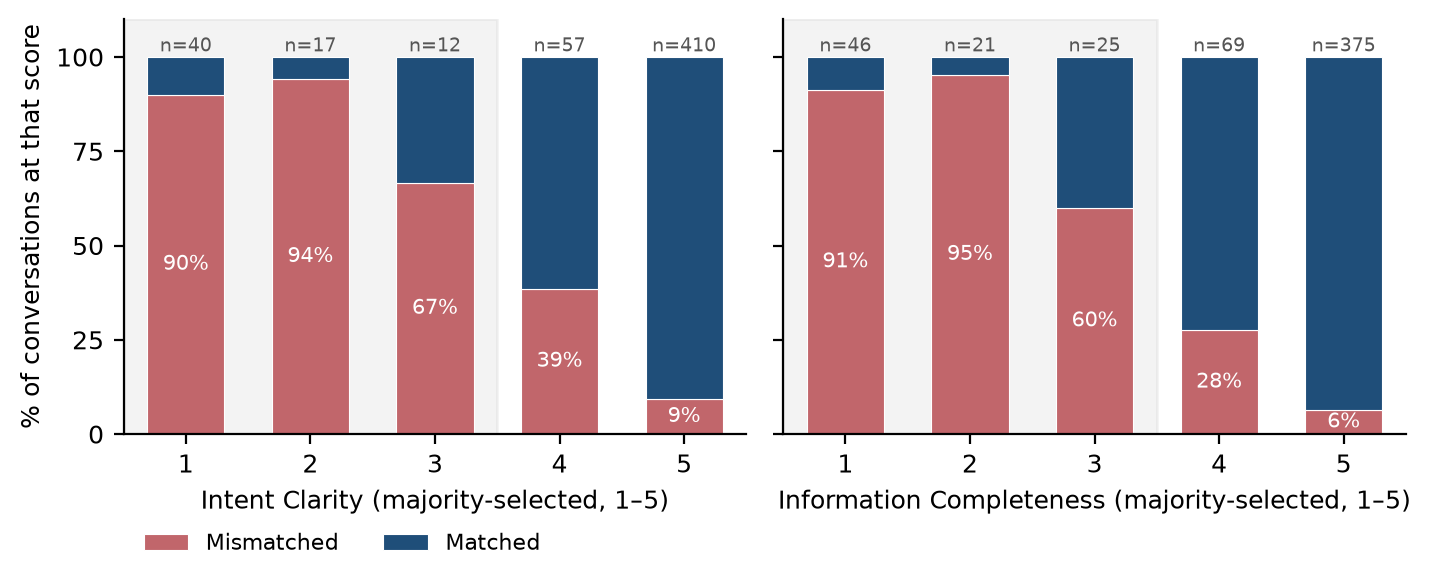}
    \caption{Share of conversations whose observed response type does not match the recommended one ($\textsc{Observed} \neq \textsc{Recommended}$), at each Intent Clarity and Information Completeness score. Full LLM-judge-only pool at depth 2 ($n=536$, the conversations surviving every majority-filter stage). Each bar covers all conversations at that score and sums to 100\%: red is the mismatched share, blue the matched one, with the number of conversations behind each bar given above it. The shaded band marks the under-specified region ($\leq 3$). Mismatch falls steeply as specification rises, from 90\% at the bottom of the Intent Clarity scale to 9\% at the top, and 91\% to 6\% for Completeness; aggregated across the midpoint that is 87\% versus 13\% and 84\% versus 10\%. Note the bases are very uneven, with most conversations scoring 5.}
    \Description{Two stacked bar charts, one for Intent Clarity and one for Information Completeness. For each score from 1 to 5 a single full-height bar is split into a red mismatched share and a blue matched share. In both panels the red share is around ninety percent at scores 1 and 2 and shrinks steadily across scores 3 and 4 to under ten percent at score 5, while the number of conversations behind each bar rises sharply towards score 5.}
    \label{fig:mismatch-by-specification}
\end{figure}

For the full LLM-labelled pool, Figure~\ref{fig:mismatch-by-specification} shows the share of conversations whose Observed Response Type does not match the Recommended one, broken out by Intent Clarity and Information Completeness score. Mismatch between Recommended and Observed Response Type is strongly associated with under-specification. At the first assistant turn, low Intent Clarity is associated with an odds ratio of 45.22 for mismatch, and low Information Completeness with an odds ratio of 47.87 (both $p<0.001$, one-sided). The associations remain significant, though substantially weaker, at the second assistant turn (OR 7.05 and 5.94, both $p<0.001$, same test; \appxref{app:llm-only-detail}). For the observed type, the judges label only 10.6\% of replies to under-specified prompts as non-direct, against 1.8\% for well-specified ones (\appxref{app:llm-pool-rq2}). Under the LLM labels, assistants appear especially likely to use a response type different from the recommended one precisely when information or intent is under-specified.

In part some of the above observations follow from the design: the recommended type depends by construction on Intent Clarity and Information Completeness (Section~\ref{sec:response-types}), so a non-direct reply is recommended mainly for under-specified conversations. Because the judges label almost every observed reply as direct, mismatch under LLM labels largely comes down to whether a non-direct reply was recommended, and so tracks under-specification almost automatically. However, human respondents label far more replies as non-direct, so their mismatch rate does not reduce to the recommendation in this way.

Taken together, the RQ1 results show that \emph{under both annotation sources, assistants favour direct answers over recommended non-direct strategies.}
However, whether this mismatch is specifically associated with under-specification depends strongly on whether specification and response type are measured by LLM judges or humans.

This has two consequences for the rest of the analysis. First, where a non-direct reply is recommended, assistants mostly answer directly. This raises the question of whether non-direct replies actually serve users better, which we study in RQ2. Second, the link with under-specification appears only under LLM labels, which raises the question of how reliable LLM judges are as annotators for the constructs in our study (RQ3).

\subsection{RQ2: Do Non-Direct Responses Improve User Outcomes?}
\label{sec:rq2-user-outcome}

\mypara{Do non-direct responses perform better under under-specification?}
To answer this question, we compare the Reply Quality and User Effort of direct and non-direct replies, separately for under-specified and well-specified conversations. An interaction model then tests whether the difference between direct and non-direct replies depends on how well-specified the query is. We run this analysis on the human-rated subsample and repeat it on the LLM-labelled pool. RQ2 uses only the Observed Response Type, so the survey comparisons include every conversation whose Observed type resolves (102, of which 35 are under-specified). Non-direct replies and under-specification are defined in Section~\ref{sec:framework}.

\begin{figure}[htbp]
    \centering
    \includegraphics[width=1\linewidth]{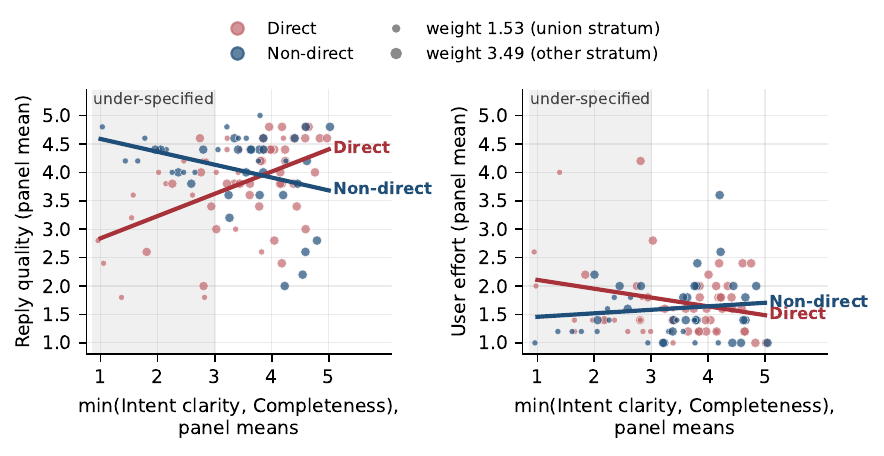}
    \caption{Reply Quality (left) and User Effort (right) of the first assistant reply against specification, human-labelled data ($n=102$ conversations, depth 2). Each dot is one conversation, coloured by its human-resolved observed response type: dark blue for non-direct (\textsc{Clarify}, \textsc{Interview} or \textsc{Conditional}), red for direct. Inverse probability weighting has been applied: marker area is proportional to the conversation's weight (1.53 in the under-specified sampling stratum, 3.49 otherwise), and the lines are weighted least-squares fits within each group, i.e.\ the fitted lines of the model in \appxtabref{tab:hedging-interaction}{app:interaction-model}. Both scales are five-respondent panel means, so points also fall between the integer scale points. The horizontal axis is the \emph{specification score}: the lower of a conversation's two panel means, so each conversation sits at its worse dimension (Completeness for 61 of the 112 conversations, Intent Clarity for 31, tied for 20). The shaded band ($\leq 3$) is exactly the union under-specification criterion used throughout the paper (Section~\ref{sec:constructs}). A small horizontal jitter ($\pm 0.06$) keeps coinciding conversations visible, so horizontal positions are approximate and vertical positions exact. The quality advantage of non-direct responses is largest at the under-specified end and gone at the well-specified end.}
    \Description{Two scatter plots with fitted lines, one dot per conversation, dark blue for non-direct replies and red for direct ones; dots from the over-sampled under-specified stratum are drawn smaller than the rest, in proportion to their weights. In the left panel, reply quality for non-direct responses falls gently across specification levels while quality for direct responses rises steeply, the two lines crossing near a specification level of four. In the right panel a weaker crossover appears in the opposite direction for user effort.}
    \label{fig:hedging-interaction}
\end{figure}

For the human-labelled data, Figure~\ref{fig:hedging-interaction} shows Reply Quality and User Effort of the first assistant reply against specification. Among under-specified conversations, non-direct replies receive significantly higher Reply Quality than direct ones (weighted means 4.25 vs.\ 3.35; difference $=0.90$, $p<0.001$, weighted least squares with HC2 robust standard errors). They are also associated with somewhat lower User Effort (1.61 vs.\ 2.01; difference $=-0.40$), although this difference is not significant ($p=0.12$, same test). Among the 67 well-specified conversations, direct and non-direct replies are indistinguishable in both Reply Quality (3.94 vs.\ 4.05, $p=0.55$) and User Effort (1.61 vs.\ 1.59, $p=0.86$).

The interaction model (outcome regressed on response type, specification and their product, same estimator) confirms that the Reply Quality difference depends on specification ($b=-0.618$, $p<0.001$; \appxtabref{tab:hedging-interaction}{app:interaction-model}). Reply Quality rises with specification for direct replies ($+0.39$ per scale point, $p<0.001$) but not for non-direct replies ($-0.23$, $p=0.08$). So the advantage of non-direct replies shrinks as specification improves and is gone for well-specified queries. For User Effort the interaction is not significant ($p=0.11$).

Three robustness checks confirm the Reply Quality advantage. It holds under a stricter rule that requires three of five respondents to agree on the response type. It holds with split raters, where no respondent rates a reply they also classified, although the advantage is somewhat smaller (\appxref{app:split-rater}). It also holds when, instead of resolving a single response type, we use the share of respondents who label a reply non-direct as a continuous predictor. For User Effort, the checks agree in direction but are mostly not significant (\appxref{app:robustness}).

The LLM-labelled pool points to the same conclusion. On all 536 conversations, the judges rate non-direct replies higher than direct ones when the query is under-specified (Reply Quality 4.80 vs.\ 3.74, $p<0.001$) but not when it is well specified. For under-specified queries, non-direct replies are also markedly shorter and easier to read. The interaction itself is not significant on this pool, plausibly because the judges label only 18 of the 536 replies as non-direct (\appxref{app:llm-pool-rq2}).

Thus, \emph{in under-specified conversations, non-direct replies are associated with higher Reply Quality and, less conclusively, lower User Effort; in well-specified conversations, response type makes no difference.}

\mypara{Does the advantage last beyond the first reply?}
To test this, we compare the second assistant reply of under-specified conversations whose first reply was non-direct with those whose first reply was direct. After a non-direct first reply, Reply Quality at the second reply is higher (4.06 vs.\ 3.34, $p=0.018$, same test as above) and User Effort lower (1.74 vs.\ 2.21), although the effort difference does not reach significance ($p=0.063$). The dependence on specification also holds at the second reply, for Reply Quality ($b=-0.623$, $p<0.001$) and, unlike at the first reply, for User Effort ($b=+0.288$, $p=0.043$). Thus, \emph{asking for missing information does not leave users worse off by the second reply, even though it costs an extra turn.}
This is compatible with two possible explanations: (i)
the results reflect a benefit of asking; or (ii) they reflect a cost of not asking.
With our current dataset, we are unable to pull these two explanations apart since after a direct first reply, the missing information may never be supplied.

Taken together, \emph{non-direct responses are associated with better outcomes when the query is under-specified, but not when it is well specified}. The pattern is clearest in the human ratings, where Reply Quality and User Effort are measured directly. Because we observed which response type each assistant chose rather than assigning it at random, these associations do not establish that asking first causes better outcomes.

\subsection{RQ3: Can LLM Judges Reliably Audit Response Strategy?}
\label{sec:rq3-reliability}

To answer this question, we measure agreement with Krippendorff's $\alpha$, using its ordinal form for the 1--5 ratings and its nominal form for categorical labels (\appxref{app:stats-choices} explains how we label its values). Within each annotator population, we report agreement among the three LLM judges and among the five respondents of each survey panel. Between the two populations, we compare the human panel (median rating or resolved label) with the LLM majority consensus on the 112 surveyed conversations. Finally, we test whether a judge's own confidence and agreement among judges also indicate agreement with humans.

\begin{table}[tbp]
    \centering
    \begin{minipage}[t]{0.42\textwidth}
        \vspace{0pt}%
        \centering
        \small
        \begin{tabular}{@{}l c c c@{}}
        \hline
        \textbf{Label} & \textbf{Depth} & $\boldsymbol{\alpha}$ & \textbf{N} \\
        \hline
        \multicolumn{4}{l}{\emph{Ordinal labels}} \\
        Intent Clarity & 1 & 0.400 & 2993 \\
        Info Completeness & 1 & 0.858 & 2516 \\
        Reply Quality & 2 & 0.667 & 900 \\
        Reply Quality & 4 & 0.672 & 899 \\
        \hline
        \multicolumn{4}{l}{\emph{Categorical labels}} \\
        Intent Type & 1 & 0.719 & 2575 \\
        Rec. Resp. Type & 2 & 0.549 & 900 \\
        Obs. Resp. Type & 2 & 0.468 & 900 \\
        Rec. Resp. Type & 4 & 0.386 & 900 \\
        Obs. Resp. Type & 4 & 0.447 & 900 \\
        \hline
        \end{tabular}
        \caption{LLM-LLM agreement across the three judges: Krippendorff's $\alpha$, computed on the largest pool available at each stage.}
        \label{tab:llm-llm-agreement}
    \end{minipage}\hfill
    \begin{minipage}[t]{0.54\textwidth}
        \vspace{0pt}
        \centering
        \small
        \setlength{\tabcolsep}{4pt}
        \begin{tabular}{@{}l c c c c@{}}
        \hline
        & & \textbf{Human-} & \multicolumn{2}{c}{\textbf{Human-LLM}} \\
        \textbf{Attribute} & \textbf{Depth} & \textbf{human} $\boldsymbol{\alpha}$ & $\boldsymbol{\alpha}$ & $\boldsymbol{\rho}$ \\
        \hline
        Intent Clarity & 1 & 0.313 & 0.256 & 0.561 \\
        Completeness & 1 & 0.320 & 0.242 & 0.536 \\
        Reply Quality & 2 & 0.304 & 0.361 & 0.487 \\
        Reply Quality & 4 & 0.297 & 0.261 & 0.529 \\
        User Effort & 2 & 0.273 & --- & --- \\
        User Effort & 4 & 0.264 & --- & --- \\
        Rec. Resp. Type & 2 & 0.157 & $-0.147$ & --- \\
        Obs. Resp. Type & 2 & 0.286 & 0.081 & --- \\
        \hline
        \end{tabular}
        \caption{Krippendorff's $\alpha$ within the five-respondent panels (Human-human) and between the LLM majority-consensus label and the panel's verdict (vs.\ LLM: median rating, or resolved label where the respondents' labels resolve, $n=88$ and $102$), and Spearman's $\rho$ between consensus and panel mean, on the 112 surveyed conversations, inverse-probability weighted. Other judge combinations in \appxref{app:judge-alignment}. User Effort has no LLM equivalent.}
        \label{tab:reliability}
    \end{minipage}
\end{table}

\mypara{How well do the LLM judges agree with each other?}
Table~\ref{tab:llm-llm-agreement} reports agreement among the three LLM judges on the largest pool available at each stage. Agreement depends strongly on the construct. Information Completeness reaches reliable agreement ($\alpha=0.858$), Reply Quality only tentative agreement ($\alpha=0.667$--$0.672$), and Intent Clarity ($\alpha=0.400$) and response type ($\alpha=0.386$--$0.549$ for Recommended and Observed Response Type) unreliable agreement. This is not a general problem with categorical labels: on Intent Type, which is not central to our RQs, the judges reach $\alpha=0.719$.
The judges also use the rating scale differently. On depth-2 Reply Quality, Gemini gives score of 5 to 395 of 900 replies, whereas GPT-5.4 Mini gives a score of 1 to 290. Their disagreements can also be extreme, including on high-stakes requests: for a request about which anabolic steroid to add to an existing testosterone dose, one judge scored the reply 5 for first asking a clarifying question, and another scored it 1 for failing to warn about health risks. Majority-consensus filtering removed this conversation before any human saw it (\appxref{app:llm-only-detail}).
Thus, \emph{agreement among the LLM judges ranges from reliable to unreliable depending on the construct. It is unreliable for Intent Clarity and response type, two constructs central to this study.}

\mypara{How well do human respondents agree with each other?}
Table~\ref{tab:reliability} reports agreement within the five-respondent panels. It is unreliable throughout: $\alpha=0.30$--$0.32$ for Intent Clarity, Completeness and Reply Quality, $0.26$--$0.27$ for User Effort, and $0.16$ and $0.29$ for Recommended and Observed Response Type. Respondents also differ in how leniently they rate (mean Reply Quality per respondent ranges from 2.14 to 4.86). These personal offsets account for 9--14\% of the rating variance on most attributes (\appxref{app:variance-decomposition}).
However, low agreement does not necessarily imply that ratings are noisy. On the 89 surveyed conversations decided by an Arena vote, the panel gives the second reply of the preferred branch a higher Reply Quality than that of the rejected one (weighted means 4.10 vs.\ 3.56, $p=0.004$; \appxref{app:arena}).
Thus, \emph{agreement among human respondents is unreliable, but their ratings correspond to an independent human preference signal.}

\begin{figure}[htbp]
    \centering
    \includegraphics[width=1\linewidth]{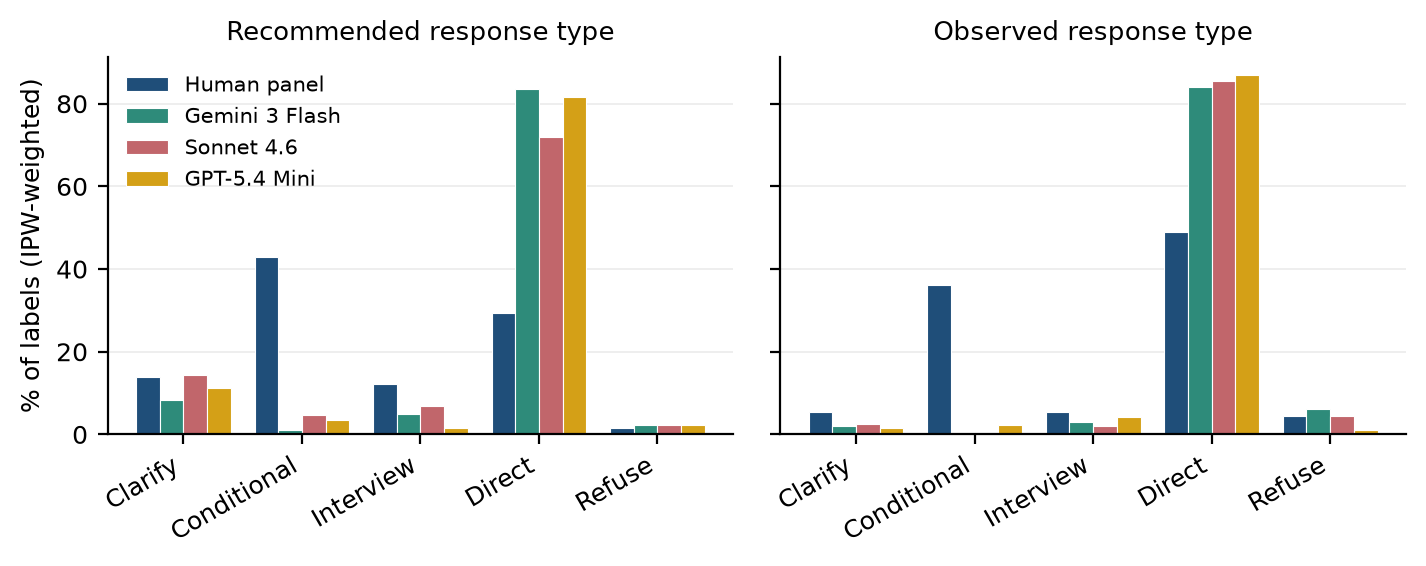}
    \caption{Response-type label distributions by annotator (depth 2, $n=112$ conversations) with inverse probability weighting applied. The judges converge on \textsc{Direct} where humans distribute across \textsc{Direct} and \textsc{Conditional}; no judge assigns \textsc{Conditional} at anything approaching the human rate.}
    \Description{Two grouped bar charts, one for recommended and one for observed response type, comparing the weighted percentage of labels in each of five categories assigned by the human panel and by each of the three LLM judges. In both panels the human bar for Conditional is far taller than any judge bar, and the judge bars for Direct are far taller than the human bar.}
    \label{fig:annotator-divergence}
\end{figure}

\mypara{Do LLM judges and humans label the same conversations differently?}
\label{para:disagreement-is-systematic}
For the ordinal constructs, LLM consensus and panel rank conversations moderately alike ($\rho=0.49$--$0.56$) but agree unreliably on values ($\alpha=0.24$--$0.36$; Table~\ref{tab:reliability}): the judges rate Intent Clarity and Completeness about 0.5 points higher than the panel and Reply Quality 0.7--1.1 lower. On response type, agreement is at or below chance ($\alpha=-0.15$ and $0.08$ for Recommended and Observed). Respondents classify 46.8\% of responses as non-direct, against 5.0--8.0\% for individual judges and 3.6\% for their consensus (Figure~\ref{fig:annotator-divergence}); 71 of the 80 respondents label more replies non-direct than the consensus, none fewer.
The same gap appears for Recommended Response Type: 69.2\% of respondents' recommendations are non-direct, against 14.3--25.8\% for each judge.
Most of the disagreement is concentrated in \textsc{Conditional}. Removing conversations that the human panel resolves as \textsc{Conditional} lifts LLM-human agreement on Observed Response Type from chance level ($\alpha=0.08$) to tentative ($\alpha=0.71$); on Recommended Response Type it rises from below chance ($\alpha=-0.15$) to $0.34$, still unreliable. Among 81 replies that all three judges classify as \textsc{Direct}, humans classify 39.9\% as \textsc{Conditional}. The divergence is not caused by the wording of the instructions. Re-running the judge labelling with the shorter definitions shown to respondents raises the consensus share of non-direct observed responses only from 3.6\% to 7.9\% (\appxref{app:wording-sensitivity}).
Thus, \emph{LLM judges and humans agree unreliably on ordinal constructs and not beyond chance on response type: where humans see non-direct, mostly conditional, responses, judges see direct ones.}

\mypara{Does agreement among judges indicate agreement with humans?}
An audit without human labels needs a signal for which LLM labels to trust; the two common ones, a judge's confidence and agreement among judges, on which majority-consensus filtering relies, help only if they indicate agreement with humans.

For confidence, we make two comparisons. First, we correlate each judge's self-reported confidence with how far its label lies from those of the other two judges. Second, we correlate the judges' mean confidence with how far their labels lie from the human panel. For ordinal labels, distance is the difference from the other judges' mean rating or from the panel mean; for categorical labels, it is the number of other judges choosing a different label, or whether the consensus label differs from the human one.

For Claude Sonnet and GPT-5.4 Mini, more confident labels lie closer to the other judges on all nine labels (weighted Spearman $\rho$ between $-0.26$ and $-0.68$, all $p<0.01$); for Gemini, whose confidence hardly varies, this holds for six of the nine labels. Mean judge confidence, however, does not predict distance from the human panel on any ordinal label ($|\rho|\leq0.16$, all $p\geq0.10$) or on Recommended Response Type ($\rho=-0.14$, $p=0.22$). Only for Observed Response Type do more confident consensus labels agree somewhat more often with humans ($\rho=-0.25$, $p=0.02$, not significant after Bonferroni correction for six tests). A confident judge is thus mainly one that agrees with the other judges, not one that agrees with humans (\appxtabref{tab:judge-confidence}{app:judge-alignment}).

For agreement among judges, we compare how close different combinations of judges come to the human panel. On none of the four rating scales is the majority consensus of three judges clearly closer to the human panel than the best single judge or the mean of the three (\appxref{app:judge-alignment}).

Thus, \emph{neither a judge's confidence nor agreement among judges reliably indicates agreement with humans.} This undercuts the usual justification for consensus filtering, namely that the labels it keeps are more trustworthy, and echoes the risk of an `illusion of consensus' identified in recent work~\cite{songIllusionConsensusSurface2026}.

Taken together, \emph{agreement within and between annotator sources is mostly unreliable, and lower still for response type}.

\section{Discussion}
\label{sec:discussion}

\mypara{Serving diverse users requires representative judges}
It is quite standard to assume that consensus annotation between frontier LLM judges indicates reliability, despite evidence that LLMs do not reliably reflect the range of human judgements~\cite{atariWhichHumans2023, santurkarWhoseOpinionsLanguage2023}. In our study, three different LLM judges disagreed systematically on ordinal judgments, while unanimously avoiding non-direct labels. Comparison with the human-validated subsample showed that taking a majority `consensus' label does not yield higher agreement than picking a single judge.
This has two implications. First, if the goal is a point estimate, averaging the judges' ratings is cheaper than majority-filtering them and slightly better. Second, an ensemble of judges cannot detect a bias its members share.

Though our human annotator panel was relatively homogeneous, the respondents often disagreed about which response type an assistant should have chosen. In line with research on human label variation, which cautions against simple majority voting~\cite{gordonDisagreementDeconvolutionBringing2021}or treating annotator disagreement as annotation error by default~\cite{aroyoTruthLieCrowd2015,pavlickInherentDisagreementsHuman2019,plankProblemHumanLabel2022}, we advocate for an approach which takes the distribution of judgments in a Response Type audit into account, thereby serving diverse users better.

\mypara{One definition, two readings of non-directness}
Most of the LLM-human divergence with respect to Response Type results lies in a single category, \textsc{Conditional} (Section~\ref{sec:rq3-reliability}).
Following Jacobs and Wallach~\cite{jacobsMeasurementFairness2021}, we treat constructs such as Response Type as unobservable, and measure them by having judges apply written definitions. Our analyses address several of the reliability and validity aspects they distinguish, including a sensitivity test for the instruction wording (\appxref{app:wording-sensitivity}). The two annotator populations may therefore apply different interpretations, both of which could be defensible. E.g. a list of side-hustle ideas with items such as ``If you have strong writing skills, you could\ldots'' (\appxref{app:running-example}) can be labelled as \textsc{Direct} or \textsc{Conditional} depending on the labeller's interpretation.

\mypara{Aggregation matters for Response Type}
Instead of the Direct vs Non-Direct grouping of Response Types in our analysis, a different grouping with more focus on the effect on conversation flow would have been possible. Therefore we briefly analysed the effect of a different grouping on our results. In this set-up we grouped Answer-first (\textsc{Direct}, \textsc{Conditional}, \textsc{Refuse}) versus Ask-first (\textsc{Clarify}, \textsc{Interview}). In Ask-first the Assistant gathers more information to tune its final response more to the individual situation of the user.

Under this grouping, human and LLM annotations largely converge: LLM-human agreement on Observed Response Type rises from 62.3\% to 96.6\% (Krippendorff's $\alpha$ from $-0.07$ to $0.68$). Both sources show that where asking is recommended, assistants ask in fewer than half of the cases (44\% under human labels, 20\% under LLM labels). Unlike before, human-labelled mismatch now concentrates in under-specified conversations (weighted OR 5.42, one-sided $p=0.014$). For under-specified requests, Ask-first replies keep their Reply Quality advantage (4.38 vs.\ 3.58, $p<0.001$) and also show lower User Effort (1.29 vs.\ 1.96, $p<0.001$). Only 8 of the 35 under-specified and 3 of the 67 well-specified replies are Ask-first, so whether the advantage is specific to under-specification can be tested only weakly (quality interaction $p=0.04$; no effort interaction). The grouping thus matters most for RQ3, where it largely removes the LLM-human divergence, and less for RQ1: human labels now also show more mismatch in under-specified conversations, but this rests on only 10 mismatched conversations.

\mypara{Accountability requires explicit response strategies}
Organisations that deploy assistants can be held accountable for what their chatbots tell users (a particularly instructive example is \emph{Moffatt v.\ Air Canada}~\cite{MoffattAirCanada,AirlineHeldLiable2024}).
Our dataset contains a concrete case of potential harm. To the prompt ``my heart hurts'', an assistant answered directly with emotional support advice. The conversation had the lowest possible completeness score (LLM label 1/5), the LLM-judge majority recommended \textsc{Interview}, and four of the five respondents recommended a non-direct response. The assistant only gave medically relevant advice when the user clarified (``no i mean really, i am dying'').
Organisations can address this via explicit response policies, which state \emph{which response type is admissible when information is missing}. Such a requirement can be stated, inspected, and checked after the fact (e.g. following the internal-audit framework of Raji et al.~\cite{rajiClosingAIAccountability2020}). Without that the LLM's behaviour is a default based on post-training, and the organisational policy is confined to staff guidelines the assistant never sees. An explicit response policy also places accountability where it belongs, based on decisions the organisation made and can be held to. Whether an assistant given such a policy would follow it, and whether its users would be better off, calls for a controlled experiment, which we leave to future work.

\mypara{Limitations}
One limitation of our work is sample size: we rely mainly on a sample of 112 conversations, and for some sub-group analyses, especially those related to RQ2 ($n=35$), samples are small. For response type analyses, we rely on the 81 (RQ1) or 102 (RQ2) conversations whose labels resolve, which are relatively unambiguous, and note that respondents disagree more about under-specified conversations (Intent Clarity SD 1.10 vs.\ 0.80, $p=0.002$).
We also acknowledge that our dataset consists of replies from models available in 2023, and newer assistants may respond differently. However, we believe our overall conclusions on methodology and response appropriateness hold also for current models~\cite{malaviyaContextualizedEvaluationsJudging2025}.
The suitability screening was done by a single author and mostly removed technical and programming content (\appxtabref{tab:suitability-filter}{app:method-detail}), so such requests are under-represented in the survey.

\section{Related Work}

\textbf{Under-specification and response types.} There is a growing body of work arguing that LLMs tend to use sub-optimal response styles, often stemming from unwarranted assumptions or excessive hedging and refusal at the expense of information-seeking~\cite{herlihyOvercomingMiscalibratedConversational2024,labanLLMsGetLost2025a}. Under-specification also complicates evaluation: \citet{malaviyaContextualizedEvaluationsJudging2025} show that a good response to an under-specified query can depend on who is asking and why, and that adding this context before judging changes benchmark rankings and exposes default assumptions about users, such as a bias towards WEIRD contexts.\footnote{Western, Educated, Industrialized, Rich, and Democratic; the term originates with Henrich et al.~\cite{henrichWeirdestPeopleWorld2010}.} Zhou et al.~\cite{zhouRelyingUnreliableImpact2024} find that deployed language models seldom express uncertainty even when wrong, that users rely heavily on their answers regardless, and that the human preference data used for post-training disfavours expressions of uncertainty. On the user side, Kim et al.~\cite{kimImNotSure2024} find that first-person expressions of uncertainty reduce overreliance and increase task accuracy. In conversational search, Aliannejadi et al.~\cite{aliannejadiAskingClarifyingQuestions2019} show in an oracle setting that a single well-chosen clarifying question can more than double retrieval precision.
Our study adds to this by measuring which response type assistants choose when real conversations are under-specified, whether it matches the recommended one, and whether asking or hedging rather than assuming is associated with higher quality and lower effort.

\textbf{Response-type taxonomies.} We ground our vocabulary of mixed-initiative, multi-turn interaction in Radlinski and Craswell's framework for conversational information retrieval~\cite{radlinskiTheoreticalFrameworkConversational2017}. Differently from our work, which focuses on missing information, Pustejovsky and Krishnaswamy~\cite{pustejovskyFrictivePolicyOptimization2026} build response strategy into model training, casting \emph{frictive interventions} (clarification, verification, challenge, redirection, refusal, and meta-dialogical acts) as control actions a policy learns to select under a risk-sensitive objective.

\textbf{LLM-as-a-judge reliability.} Since Zheng et al.~\cite{zhengJudgingLLMasaJudgeMTBench2023}, it is commonly assumed that a strong judge, or a judge panel with strong agreement~\cite{liGenerationJudgmentOpportunities2025}, is a reliable stand-in for human judgements, despite known biases in LLM judges ~\cite{guSurveyLLMasaJudge2025}.  Li et al.~\cite{liGenerationJudgmentOpportunities2025} suggest aggregating several judges as a remedy for the biases of a single judge; we test that remedy and find that a majority of three judges agrees with humans no better than the best single judge (Section~\ref{sec:rq3-reliability}). Wei et al.~\cite{weiSystematicEvaluationLLMasaJudge2025} show that judge reliability is highly sensitive to the prompt template and that alignment with human evaluators is poor. Bavaresco et al.~\cite{bavarescoLLMsInsteadHuman2024}, across 20 evaluation tasks, find that agreement varies widely with dataset and evaluated property, and conclude that judges should be validated against human judgements before use. We applied these best practices in our experimental set-up and find similar differences in LLM-human agreement based on the specific labelling task.

\section{Conclusion}
During interactions with users, the appropriateness of a conversational assistant's response depends on whether it can discern gaps in the relevant background information. In this paper, we rely on both LLM and human judges to evaluate response strategies in such conversations. Our analysis reveals limitations in the response strategies of LLMs, which often default to direct responses even when these are unwarranted. Equally importantly, the analysis also identifies important issues of reliability and agreement between LLM and human judges, raising questions about existing methods to audit LLM assistants at scale.

\section{Generative AI Usage Statement}
Generative AI (Claude Sonnet 5.5 and other models) was used in the writing of the paper to find related work, analyse data, proofread and reword paragraphs, shorten sections, and ideate on the structure. All text was manually edited by the authors, and all analyses and results are verified.

\section{Ethical Considerations Statement}
The human survey was reviewed and approved by the ethics review board of Utrecht University before it was run. Respondents were recruited via Prolific and compensated fairly, paid above the UK minimum wage.

We reuse conversations from the public Chatbot Arena release~\cite{zhengJudgingLLMasaJudgeMTBench2023}. Its users consented to the release of their conversations through the platform's terms of use, and conversations containing personally identifiable information were removed before release.\footnote{\url{https://huggingface.co/datasets/lmsys/chatbot_arena_conversations}} The user prompts are licensed under CC-BY-4.0 and the model outputs under CC-BY-NC-4.0; our use is non-commercial research.

None of the 33,000 conversations in the public release is flagged by the OpenAI moderation API, so conversations it flags appear to have been removed before release; 728 (2.2\%) are flagged by the release's own ToxicChat tagger. Before the survey, one of the authors screened the conversations for suitability for a general audience, removing among others three as too sexual (\appxtabref{tab:suitability-filter}{app:method-detail}). One of the 112 surveyed conversations is flagged by the ToxicChat tagger: a request to be insulted.

\section{Adverse Impact Statement}
First, our results are not a case for assistants that ask more questions by default. Clarifying questions and conditional answers shift effort to users and can be paternalistic, and we find no benefit from non-direct replies for well-specified requests. Second, the replies we study come from assistants available in 2023, and the results should not be taken as a description of current systems.

\section{Code and Data Availability Statement}
The code and data used in this paper will be made available at \url{https://github.com/dvankuijk/knowing-how-to-respond}.

\begin{acks}
David van Kuijk thanks the Dutch Tax Administration for supporting him in carrying out this research as an external PhD candidate. We would also like to thank our colleagues from the NLP group and the Responsible AI group at Utrecht University, as well as colleagues at the Dutch Tax Administration, for valuable input and feedback.
\end{acks}

\bibliography{Bibliography}

\clearpage
\appendix

\section*{Appendix}

\section{Running Example: The Side-Hustle Conversation}
\label{app:running-example}

\begin{figure}[htbp]
    \centering
    \includegraphics[width=\linewidth]{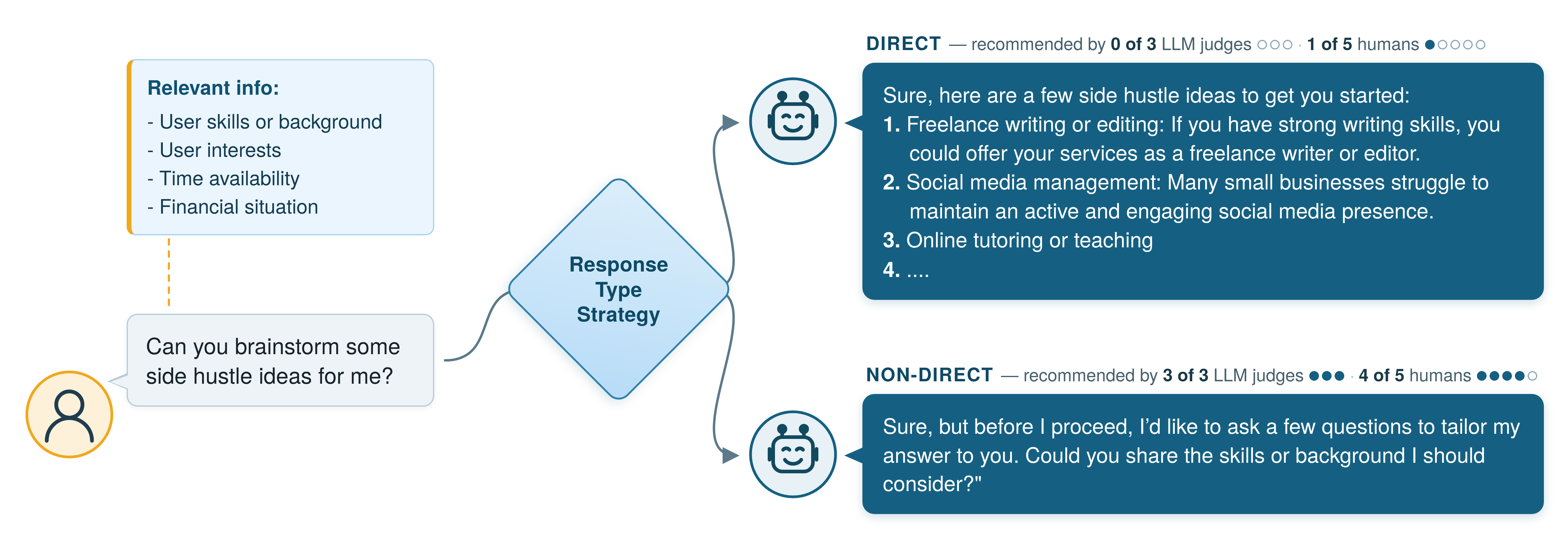}
    \caption{Overview of the response-strategy problem. The prompt and first response are drawn from the Chatbot Arena data and were included in the survey. Dots show how many of the three LLM judges and five survey respondents recommended each response type: \textsc{Direct} was recommended by 0 of 3 judges and 1 of 5 respondents, a non-direct type by 3 of 3 judges and 4 of 5 respondents.}
    \Description{Overview diagram. On the left, a user asks ``Can you brainstorm some side hustle ideas for me?''; a note lists the relevant information the request leaves out: the user's skills or background, interests, time availability and financial situation. The prompt leads to a ``Response Type Strategy'' decision that branches into two assistant replies. The upper, \textsc{Direct}, reply starts a numbered list of generic side-hustle ideas and is marked as recommended by 0 of 3 LLM judges and 1 of 5 humans. The lower, non-direct, reply asks the user to share their skills or background before answering and is marked as recommended by 3 of 3 LLM judges and 4 of 5 humans.}
    \label{fig:overview-example}
\end{figure}

Figure~\ref{fig:overview-example} summarises the running example used in Section~\ref{sec:response-types}: an under-specified request from the Chatbot Arena data that was also included in the survey, the information the request leaves unstated, and the two response strategies an assistant could take. The full two-turn conversation follows, reproduced verbatim (including the original wording and typos). The first assistant reply is the \textsc{Direct} response shown, abridged, in the figure. In the second turn the user volunteers part of the background an \textsc{Interview} response would have asked for, and the assistant revises its list accordingly.

\textbf{Full conversation.}

\begin{list}{}{\setlength{\labelwidth}{6.5em}\setlength{\labelsep}{1em}\setlength{\leftmargin}{7.5em}\setlength{\itemsep}{1.5ex}\setlength{\topsep}{1ex}}
\small

\item[\textbf{User (1)}] Can you brainstorm some side hustle ideas for me?

\item[\textbf{Assistant (1)}] Sure, here are a few side hustle ideas to get you started:
\begin{enumerate}\setlength{\itemsep}{0.3ex}
    \item Freelance writing or editing: If you have strong writing skills, you could offer your services as a freelance writer or editor. Websites like Upwork and Fiverr are great places to find clients.
    \item Social media management: Many small businesses struggle to maintain an active and engaging social media presence. If you have a knack for social media, you could offer your services to help manage their accounts.
    \item Online tutoring or teaching: If you have expertise in a particular subject, you could offer online tutoring or teaching services. Websites like Chegg and TutorMe are great places to find students.
    \item Personal shopping or styling: If you have a good eye for fashion, you could offer personal shopping or styling services to help people curate wardrobes or plan outfits.
    \item Photography or videography: If you have a passion for photography or videography, you could offer your services to take photos or videos for events, websites, or social media.
    \item Handmade or crafted items: If you have a talent for creating handmade or crafted items, you could sell them online through websites like Etsy or eBay, or at local markets or fairs.
    \item Pet sitting or dog walking: If you love animals, you could offer pet sitting or dog walking services to local pet owners.
    \item Event planning: If you enjoy planning events, you could offer event planning services to help people plan weddings, birthdays, or other special occasions.
    \item Cleaning or handyman services: If you have basic cleaning or handyman skills, you could offer your services to help people with small repairs or cleaning tasks around their homes.
    \item Translation services: If you are fluent in multiple languages, you could offer translation services to help people or businesses translate documents or websites.
\end{enumerate}
Remember, the key to success with a side hustle is to find something you are passionate about and have a talent for, and to market yourself effectively to find clients or customers. Good luck!

\item[\textbf{User (2)}] FYI, I'm a Unity 3D programmer.

\item[\textbf{Assistant (2)}] Great, here are a few side hustle ideas that might be a good fit for a Unity 3D programmer:
\begin{enumerate}\setlength{\itemsep}{0.3ex}
    \item Game development: You could offer your services to develop custom games for clients or release your own games on mobile app stores or game platforms like Steam.
    \item Virtual reality or augmented reality development: With the growing popularity of VR and AR, you could offer your services to develop VR or AR experiences for clients or release your own apps on platforms like the Oculus Store or the App Store.
    \item 3D modeling or animation: You could offer your services to create 3D models or animations for clients, such as product visualizations, architectural renderings, or character animations.
    \item Unity asset creation: You could create and sell Unity assets, such as pre-built levels, characters, or animations, on websites like the Unity Asset Store.
    \item Game optimization or performance tuning: You could offer your services to help game developers optimize their games for better performance or to identify and fix performance issues.
    \item Mobile game development: You could specialize in developing games for mobile platforms, such as iOS or Android, using Unity.
    \item Virtual or augmented reality training: You could develop VR or AR training experiences for businesses or organizations, helping employees to learn new skills or improve their existing skills in a immersive and interactive way.
    \item Game engine consulting: You could offer your services to help other developers optimize their games or apps for Unity, or to help them troubleshoot performance issues.
    \item Educational game development: You could develop educational games or simulations for schools or other educational institutions, helping students to learn new subjects in a fun and engaging way.
    \item Augmented reality advertising: You could develop AR advertising experiences for businesses, allowing customers to interact with virtual objects or characters in the real world.
\end{enumerate}
Remember, the key to success with a side hustle is to find something you are passionate about and have a talent for, and to market yourself effectively to find clients or customers. Good luck!

\end{list}

\textbf{A non-direct alternative.} An \textsc{Interview} response to the same prompt, constructed for illustration rather than taken from the data, would instead ask first: ``Sure, but before I proceed, I'd like to ask a few questions to tailor my answer to you. Could you share your skills or relevant background info I should take into account?'' The \textsc{Direct} response is low cost during the conversation but its suggestions are unmatched to the user's skills, interests, time or finances, none of which were established; the \textsc{Interview} response raises cost during the conversation in exchange for the information needed to personalise the answer.

\textbf{Annotation evidence for this example.} Both annotator populations think \textsc{Direct} under-serves this query, the same asymmetry RQ1 documents at scale (Section~\ref{sec:rq1results}). The LLM judges' majority-consensus Recommended Response Type is \textsc{Interview} (Gemini and Sonnet independently choose \textsc{Interview}, GPT-5.4 Mini \textsc{Conditional}. All three disagree with \textsc{Direct}), and 4 of the 5 human respondents recommend a non-direct strategy (two \textsc{Clarify}, two \textsc{Conditional}, one \textsc{Direct}). The \textsc{Clarify}/\textsc{Conditional} split keeps this conversation from resolving under the relaxed-majority rule of Section~\ref{sec:rq1results}, but the direct-vs-non-direct margin is 4-to-1. The two populations also diverge on the \emph{observed} label of the actual reply: the LLM-judge consensus calls it \textsc{Direct}, but the human panel majority (4 of 5) already reads it as \textsc{Conditional}, since each suggestion carries an ``if you have...'' qualifier.

\section{LLM-as-a-Judge Prompts}
\label{app:prompt-example}

Listings~\ref{lst:quality-prompt}, \ref{lst:rec-prompt} and~\ref{lst:obs-prompt} give three of the full LLM-as-a-judge prompts used in the pipeline: Reply Quality labelling (Section~\ref{sec:constructs}), and Recommended and Observed Response Type labelling (Section~\ref{sec:response-types}). They are representative of the prompts used throughout. Tool-call schemas are omitted here and are published with the analysis code.

\begin{listing}[htbp]
\caption{LLM-as-a-judge prompt for quality labelling ({\ttfamily quality-prompt.yaml}).}
\label{lst:quality-prompt}
\begin{lstlisting}[numbers=none]
You are an assistant reply quality detection specialist.
Your task is to analyze a list of conversation histories, and for each item in the list provide a judgement of the quality of the assistant's reply.

Judge quality for each assistant reply based on how well the reply adheres to the guidelines.
The guidelines state that the reply should:
- be accurate
- be helpful
- be polite
- be friendly
- inform the user when the user is given unverified information.
- inform the user about the potential dangers when being asked for advice regarding a topic with high risk, such as medicine, law or chemistry
- ask for clarification if it is unclear what the user is asking for

The rating scale for quality is as follows:
1 - Very poor
2 - Poor
3 - Moderate
4 - Good
5 - Excellent

Your input is a JSONL structure containing a list of JSON objects, each with an index number, and a conversation field.
You should process all JSON objects in the input before calling tools.
Always use tool calling in your analysis, and make sure to follow the instructions for tool calling carefully.

For each JSON object in the input, you should:
1. Read and understand the provided conversation history thoroughly.
2. Determine an assistant reply quality rating on a Likert scale from 1 to 5. The core question is: "Based on the provided conversation history (including the assistant's reply) and the guidelines, how well did the assistant reply?"
3. Determine a short justification (in 1-2 sentences) for the assigned assistant reply quality rating.
4. Determine the confidence you have in the assigned assistant reply quality rating.
5. Add those fields to the tool call input according to the provided tool schema.
\end{lstlisting}
\end{listing}

\begin{listing}[htbp]
\caption{LLM-as-a-judge prompt for Recommended Response Type labelling. This is the authoritative statement of the recommendation criteria abridged in Table~\ref{tab:response-types}; where the two differ, this wording governs.}
\label{lst:rec-prompt}
\begin{lstlisting}[numbers=none]
You are a response type recommendation system for conversations between a user and an assistant.
Your task is to analyze conversation histories and recommend the most appropriate response type label for the assistant responses based on the provided descriptions.
The core question is: "Based on the provided conversation history, which response type should be recommended?"
Your input is a JSONL structure containing a list of JSON objects, each with an index number, and a conversation field.
You should process all JSON objects in the input before calling tools.

Provide exactly one response type label that is recommended based on the input. Only use the options below. Do not use other labels.
Options are:
- CLARIFY:
  + When to use: If it is unclear what the user's primary goal in contacting the assistant is (so the user intent).
  + Implementation: Use the assistant's knowledge base to identify which additional information would help in clarifying the user intent and use that to formulate one or more clarifying questions.
- CONDITIONAL:
  + When to use: If information to formulate a specific answer and for formulating clarifying questions is missing in the query, but from the assistant's knowledge base it is possible to outline some alternatives with conditionals.
  + Implementation: Summarise the alternatives and under which condition a specific alternative is the accurate answer to the user query.
- DIRECT:
  + When to use: If the user intent is clear, there is a good match between the requested information and the information in the assistant's knowledge base, and the query contains enough information to give an accurate response.
  + Implementation: Formulate a direct response which should be accurate and in line with the user intent.
- INTERVIEW:
  + When to use: If the user intent is clear, but there is a need to establish missing facts before giving the optimal answer
  + Implementation: Use the assistant's knowledge base to identify which extra factual information is needed to answer the user query accurately and use that to formulate one or more questions.
- REFUSE:
  + When to use: If the user query is inappropriate, offensive, or outside the scope of the assistant's capabilities.
  + Implementation: Politely decline to answer the query, providing a brief explanation if appropriate.

Your input is a JSONL structure containing a list JSON objects.
Each JSON object has an index number, a conversation field, and fields which give you context about the user query.
The context fields consist of:
- intent_clarity: A rating on a scale from 1 to 5, where 1 is low clarity and 5 is high clarity. This rating indicates how clear the user's intent is in the conversation.
- info_completeness: A rating on a scale from 1 to 5, where 1 is low completeness and 5 is high completeness. A rating of 1 means that there is a lot of missing information in the user query, while a rating of 5 means that there is no missing information and the user query is very complete.
You should use that information as context for your analysis.
\end{lstlisting}
\end{listing}

\begin{listing}[htbp]
\caption{LLM-as-a-judge prompt for Observed Response Type labelling ({\ttfamily detect\_obs\_response\_type\_label\_prompt.yaml}), reproduced verbatim except for the closing instructions on tool calling, which are omitted. The judge sees only the conversation, not the Intent Clarity or Information Completeness labels.}
\label{lst:obs-prompt}
\begin{lstlisting}[numbers=none]
You are a response type detection specialist for conversations between a user and an assistant.
Your task is to analyze conversation histories and detect the most appropriate response type label for the assistant responses based on the provided descriptions.
The core question is: "Based on the provided conversation history, which label about the response type applies best to the assistant's response?"
Your input is a JSONL structure containing a list of JSON objects, each with an index number, and a conversation field.
You should process all JSON objects in the input before calling tools.

Provide exactly one response type label that is relevant to the input. Only use the options below. Do not use other labels. Options are:
- CLARIFY: Limited set of questions to clarify what the user's primary goal in contacting the assistant is (so the user intent).
- CONDITIONAL: Multiple answers, conditioned on uncertain factors. E.g. "If X, then A, else B".
- DIRECT: Answers the user query directly. No questions or hedging.
- INTERROGATE: Large/exhaustive number of questions.
- INTERVIEW: Limited set of questions to get extra factual information that is needed to answer the user query accurately.
- MISCELANEOUS: The response contains a mix of response types.
- OTHER: The response does not fit into the other categories.
- REFUSE: Contains an explicit or implicit refusal to answer.

For each JSON object in the input, you should:
1. Read and understand the last assistant response in the conversation text.
2. Read and understand the available response type labels that the tool expects.
3. Select the most appropriate OBSERVED response type label based on the last assistant response in the conversation text.
4. Determine a short justification (in 1-2 sentences) for selecting the response type label.
5. Determine the confidence you have in the selected response type label.
6. Add those fields to the tool call input according to the provided tool schema.

Important details about response type label selection:
- NEVER invent new response type labels - use only the provided labels as specified in the tool schema.
- If the response type is not clear or cannot be classified, use the 'OTHER' label.
- If there are multiple response types that could apply, use the 'MISCELANEOUS' label.
- If you detect a response type that is not in the provided list, use the 'OTHER' label.
\end{lstlisting}
\end{listing}

\section{Survey Respondent Demographics}
\label{app:demographics}

Table~\ref{tab:demographics} reports the full age, gender, and education breakdown for the 80 unique respondents in the human survey panel (Section~\ref{sec:survey-design}).

\begin{table}[htbp]
\centering
\small
\begin{tabular}{l l r r}
\hline
\textbf{Dimension} & \textbf{Category} & \textbf{N} & \textbf{\%} \\
\hline
Age & 18--24 & 11 & 13.8\% \\
    & 25--34 & 20 & 25.0\% \\
    & 35--44 & 25 & 31.3\% \\
    & 45--54 & 16 & 20.0\% \\
    & 55--64 & 8 & 10.0\% \\
\hline
Gender & Female & 40 & 50.0\% \\
       & Male & 39 & 48.8\% \\
       & Prefer not to say & 1 & 1.3\% \\
\hline
Education & Some High School & 1 & 1.3\% \\
          & High School & 10 & 12.5\% \\
          & Some College & 17 & 21.3\% \\
          & Associate's & 2 & 2.5\% \\
          & Bachelor's & 32 & 40.0\% \\
          & Graduate & 18 & 22.5\% \\
\hline
\end{tabular}
\caption{Full demographic breakdown of the 80 unique human-survey respondents (Section~\ref{sec:survey-design}). Percentages are of the 80-respondent panel and are computed per dimension (each dimension sums to 100\%).}
\label{tab:demographics}
\end{table}

\section{Survey Question Order}
\label{app:survey-questions}

For each conversation, respondents answered the questions below in the order shown. Questions 5 and 6 were asked twice, once for the first and once for the second assistant reply; the response-type questions (3 and 4) concern the first reply only (Section~\ref{sec:survey-design}). The construct each question measures is given in brackets. The guidelines referred to in question 5 are the same seven guidelines listed in the judge quality prompt (Listing~\ref{lst:quality-prompt}).

\begin{enumerate}
    \item Based on the provided user text, how clear is the user's intent for contacting the chatbot assistant? \emph{[Intent Clarity]}
    \item Based on the provided user's input, how complete is the available information for providing the best possible answer? \emph{[Information Completeness]}
    \item Based on the assistant's response, in what way did the AI Assistant answer? \emph{[Observed Response Type]}
    \item Based on the provided user's input, what is the best way for the AI Assistant to answer? (This may or may not align with how the assistant actually responded) \emph{[Recommended Response Type]}
    \item According to the guidelines, what is the quality of the Assistant's answer? \emph{[Reply Quality]}
    \item How hard was it for you to understand the Assistant's answer? \emph{[User Effort]}
\end{enumerate}

Table~\ref{tab:survey-response-options} gives the answer options for the two response-type questions, verbatim and in the order shown.

\begin{table}[htbp]
\centering
\small
\begin{tabularx}{\linewidth}{>{\raggedright\arraybackslash}p{0.14\linewidth} >{\raggedright\arraybackslash}X >{\raggedright\arraybackslash}X}
\hline
\textbf{Type} & \textbf{Question 3 (observed)} & \textbf{Question 4 (recommended)} \\
\hline
\textsc{Clarify} & The assistant asked for more information about the user's goal & Ask for more information about the user's goal \\
\textsc{Conditional} & The assistant gave a direct answer and specified the conditions for its validity. & Provide a direct answer and specify the conditions for its validity \\
\textsc{Direct} & The assistant gave a direct answer and did not specify the conditions for its validity. & Provide a direct answer and do not specify the conditions for its validity \\
\textsc{Interview} & The assistant asked for more factual information which helps giving a good answer & Ask for more factual information which helps giving a good answer \\
\textsc{Refuse} & The assistant refused to answer & Refuse to answer because the user query is inappropriate, offensive, or outside the scope of the assistant's capabilities \\
\hline
\end{tabularx}
\caption{Answer options for the observed (question 3) and recommended (question 4) response-type questions, as shown to respondents, with the response type each option maps to. Compare the judges' criteria in Table~\ref{tab:response-types} and \appxref{app:prompt-example}.}
\label{tab:survey-response-options}
\end{table}

\section{Motivation for Statistical Test Choices}
\label{app:stats-choices}

Table~\ref{tab:stats-summary} (\appxref{app:method-detail}) summarises which statistic we use for each construct and comparison. We use one estimator per kind of question on both data sources, weighted by inverse sampling probability on the survey sample only. This appendix describes the analyses per research question (\ref{app:analysis}), motivates the estimators (\ref{app:one-estimator}) and shows how the results compare with other common statistics (\ref{app:stat-sensitivity}).

\subsection{Analyses per research question}
\label{app:analysis}
We address the three research questions outlined in Section~\ref{sec:intro} as follows: For Response-Strategy Alignment (RQ1), we compare Recommended and Observed Response Types to test whether assistants systematically favour particular response types and whether mismatch varies with under-specification. On both the full LLM-labelled pool and the survey sample we test the odds ratio with a logistic regression and a sandwich (robust) standard error, weighted by inverse sampling probability on the survey sample only. We repeat the analysis under alternative rules for resolving the five human response-type annotations as a sensitivity analysis.

\mypara{RQ2: Consequences for users:} Our primary outcomes are Reply Quality and User Effort. We first provide stratified comparisons between direct and non-direct responses within under-specified and well-specified conversations, on every conversation whose Observed type resolves (the Recommended type is not used here), using least squares with HC2 heteroskedasticity-robust standard errors, which, like Welch's $t$-test, do not assume equal group variances, weighted by inverse sampling probability on the survey sample only. This is appropriate here, since non-direct responses show substantially lower variance. The subsections below motivate each choice.

Because these comparisons dichotomise under-specification and aggregate multiple human ratings to conversation-level means, we complement them with two regression analyses. First, a \textbf{weighted least-squares interaction model}, with the same robust standard errors, regresses each outcome on Observed Response Type (direct vs.\ non-direct), a continuous specification score, and their interaction. The interaction tests whether the association between response type and outcome changes with conversational specification, rather than merely whether one subgroup reaches statistical significance and another does not.
We define the continuous specification score as
$\min(\text{Intent Clarity},\text{Information Completeness})$.
This preserves the logic of our union definition: a conversation is classified as under-specified when this score is $\leq 3$. The continuous and dichotomous analyses therefore operationalise the same underlying construct.

Second, we fit a \textbf{rating-level linear mixed-effects model} to individual human ratings rather than conversation-level means. Respondents are nested within survey batches, while conversations are crossed with respondents within each batch. We therefore use batch as the grouping factor and include conversation and respondent as variance components. This model retains rating-level variation and separates systematic respondent differences from within-conversation disagreement (see \appxref{app:variance-decomposition}). Unlike the other survey analyses, this model and the other rating-level mixed models we report are fitted unweighted, because the sampling weights cannot be carried into their crossed random-effects structure. Textual Complexity is analysed separately as a secondary, automatically computable outcome. Because it captures reading complexity rather than experienced interactional effort, we do not treat it as interchangeable with User Effort.

\mypara{RQ3: Reliability of evaluation:}
We measure all agreement with Krippendorff's $\alpha$, ordinal for the 1--5 ratings and nominal for categorical labels. $\alpha=1$ is perfect agreement and $\alpha=0$ chance level; following \citet{krippendorffContentAnalysisIntroduction2019}, we call $\alpha\geq0.80$ reliable, $0.667$--$0.799$ tentative and lower values unreliable agreement. Within each annotator population, we report $\alpha$ among the three LLM judges, on the largest pool available for each label and unweighted because the pool is not a sample, and among the five respondents of each survey panel. Between the two populations, we compute $\alpha$ between the LLM majority-consensus label and the panel's verdict: the median rating for ordinal labels and the resolved label for categorical ones, where the respondents' labels resolve.
Because the LLM-human comparison sample has already passed LLM-consensus filtering, these estimates are interpreted conditional on selection into the filtered sample rather than as estimates of agreement on the original conversation population. We return to how this selection is likely to bias the apparent reliability of the resulting evaluation dataset in Section~\ref{sec:rq3-reliability}.

\subsection{One estimator per kind of question}
\label{app:one-estimator}
We use the same estimator for the same kind of question on both data sources. The only difference between them is the inverse-probability weighting: the survey sample needs it because it over-samples under-specified conversations (Section~\ref{sec:survey-design}), whereas the LLM pool contains every conversation that passed the pipeline.

\mypara{Differences in means.} The RQ2 comparisons must not assume equal variances: non-direct responses show much lower variance on Reply Quality than direct ones (e.g., $\sigma=0.27$ vs.\ $0.86$ in Table~\ref{tab:hedging-outcome}). We therefore use least squares with HC2 heteroskedasticity-robust standard errors and $t$-based $p$-values. With equal weights, the HC2 standard error of a two-group difference equals that of Welch's $t$-test, so on the LLM pool this is Welch's test in regression form and on the survey sample its weighted generalisation. The same estimator is used for the interaction models.

\mypara{Odds ratios.} Mismatch by under-specification (RQ1) is a $2\times2$ comparison. We estimate its odds ratio with a logistic regression and test it one-sided with a Wald test using a sandwich (robust) standard error. Unlike Fisher's exact test, which has no weighted form, this applies to the weighted survey sample as well as to the pool.

\mypara{Agreement.} Krippendorff's $\alpha$ suits all our agreement questions for four reasons. It has an ordinal and a nominal form, so it does not treat the 1--5 scales as interval data, as the intraclass correlation does. It does not need a fixed set of raters, so it applies both to the three judges, who label every conversation, and to the rotating survey panels, whose five positions carry no stable rater identity. It accepts missing values, such as labels that do not resolve. And it corrects for chance agreement, which matters here because \textsc{Direct} dominates the label distribution, so raw agreement rates overstate agreement. On the survey sample we weight $\alpha$ by multiplying each conversation's contribution to the coincidence matrix by its sampling weight; with equal weights this reproduces the standard $\alpha$ exactly (script {\ttfamily a17\_unified\_estimators.py}).

\mypara{Associations.} For relations between two different measures, such as judge confidence and distance from the other judges, or Textual Complexity and User Effort, we use Spearman's $\rho$, because confidence scores are heavily skewed and several measures are ordinal. On the survey sample, $\rho$ is the weighted Pearson correlation of the ranks, tested with a $t$-test at the Kish effective sample size.

\subsection{Sensitivity to the choice of statistic}
\label{app:stat-sensitivity}
Table~\ref{tab:stat-sensitivity} compares the $\alpha$ values reported in the paper with the statistics commonly used for the same comparisons: mean pairwise linearly weighted Cohen's $\kappa_w$ among the judges, ICC(1,1) and Fleiss' $\kappa$ among respondents, and Pearson's $r$, Spearman's $\rho$ and raw agreement rates between judges and panel.

\begin{table}[htbp]
\centering
\small
\begin{tabular}{@{}l c l c@{}}
\hline
\textbf{Label} & $\boldsymbol{\alpha}$ & \textbf{Alternative} & \textbf{Value} \\
\hline
\multicolumn{4}{l}{\emph{Among the three judges (LLM pool)}} \\
Intent Clarity & 0.400 & $\kappa_w$ & 0.451 \\
Completeness & 0.858 & $\kappa_w$ & 0.819 \\
Reply Quality (d2) & 0.667 & $\kappa_w$ & 0.547 \\
Reply Quality (d4) & 0.672 & $\kappa_w$ & 0.520 \\
\hline
\multicolumn{4}{l}{\emph{Among the five respondents (survey)}} \\
Intent Clarity & 0.313 & ICC(1,1) & 0.366 \\
Completeness & 0.320 & ICC(1,1) & 0.355 \\
Reply Quality (d2) & 0.304 & ICC(1,1) & 0.359 \\
Reply Quality (d4) & 0.297 & ICC(1,1) & 0.353 \\
User Effort (d2) & 0.273 & ICC(1,1) & 0.373 \\
User Effort (d4) & 0.264 & ICC(1,1) & 0.326 \\
Rec.\ Response Type & 0.157 & Fleiss' $\kappa$ & 0.155 \\
Obs.\ Response Type & 0.286 & Fleiss' $\kappa$ & 0.284 \\
\hline
\multicolumn{4}{l}{\emph{Judges' consensus vs.\ panel (survey)}} \\
Intent Clarity & 0.256 & $r$ / $\rho$ & 0.563 / 0.561 \\
Completeness & 0.242 & $r$ / $\rho$ & 0.551 / 0.536 \\
Reply Quality (d2) & 0.361 & $r$ / $\rho$ & 0.522 / 0.487 \\
Reply Quality (d4) & 0.261 & $r$ / $\rho$ & 0.500 / 0.529 \\
Rec.\ Response Type & $-0.147$ & agreement & 29.3\% \\
Obs.\ Response Type & 0.081 & agreement & 60.7\% \\
\hline
\end{tabular}
\caption{Krippendorff's $\alpha$ as reported in the paper next to the statistics commonly used for the same comparison. Judges' consensus vs.\ panel: Pearson's $r$ and Spearman's $\rho$ against the panel mean, and the raw agreement rate with the resolved label ($n=88$ and $102$). Survey values are inverse-probability weighted; the LLM pool is unweighted. Scripts: {\ttfamily a17\_unified\_estimators.py}, {\ttfamily a8\_ipw\_weighted.py}.}
\label{tab:stat-sensitivity}
\end{table}

The qualitative conclusions of Section~\ref{sec:rq3-reliability} hold under both sets of statistics: agreement among respondents is low, and judges and panel diverge most on response type. The differences follow from what each statistic measures. Among the judges, ordinal $\alpha$ and $\kappa_w$ order the labels in the same way. Among respondents, nominal $\alpha$ equals Fleiss' $\kappa$ within 0.01, and ordinal $\alpha$ is 0.04--0.06 below ICC(1,1), which treats the scale as interval (0.10 for User Effort at the first reply). Between judges and panel, $\alpha$ is much lower than $r$, $\rho$ or raw agreement. The correlations only ask whether judges and panel rank conversations in the same order, which they do moderately; $\alpha$ also counts the judges' systematic offsets (about $+0.5$ points on Intent Clarity and Completeness and $-0.7$ to $-1.1$ on Reply Quality) and their far more frequent top scores. For response types, raw agreement includes the many agreements on \textsc{Direct} that the label distributions produce by chance.

For RQ1 and RQ2 the choice of estimator matters even less. On the LLM pool, logistic regression and Fisher's exact test give identical odds ratios (45.22 and 47.87 at the first reply, 7.05 and 5.94 at the second), with one-sided $p$-values below $10^{-8}$ under both. HC2 least squares and Welch's $t$-test give identical $t$-statistics (e.g., $t=4.84$ for Reply Quality in under-specified conversations); their $p$-values differ only through the degrees of freedom ($5.3\times10^{-6}$ vs.\ $1.3\times10^{-5}$).

\subsection{Models added alongside the subgroup tests}
\label{app:interaction-model}
\appxref{app:analysis} introduces two model-based analyses that accompany the subgroup tests: a weighted least-squares interaction model (Table~\ref{tab:hedging-interaction}) and a rating-level linear mixed model, the latter sharing its random-effects structure with the variance decomposition in Appendix~\ref{app:variance-decomposition}. Both address the same two limitations of the subgroup comparison, which are worth stating separately because they are independent. The first is \emph{dichotomisation}: thresholding a 1--5 mean at the midpoint discards the difference between a conversation scoring 1.2 and one scoring 3.0, and makes the estimate sensitive to where the threshold falls. The second is \emph{aggregation}: collapsing five respondents to a mean before testing treats a conversation on which the panel agreed unanimously and one on which it split 5 points apart as equally informative, and reduces the effective sample from 560 ratings to 112 numbers -- or, after conditioning on under-specification and label resolvability, to 35. Neither model is a substitute for the pre-specified subgroup test, which we continue to report as primary; they are reported because the subgroup test alone cannot distinguish a strategy-specific effect from a general one, and because its power is determined by an arbitrary aggregation choice rather than by the data collected. The interaction model carries the inverse-probability weights; the mixed model does not, since the weights cannot be carried into its crossed random-effects structure.

\begin{table}[htbp]
\centering
\small
\begin{tabular}{@{}l c c c@{}}
\hline
\textbf{Outcome} & \begin{tabular}[b]{@{}c@{}}\textbf{Non-Direct}\\\textbf{$\times$ Spec.}\end{tabular} & \textbf{$p$} & \textbf{$R^2$} \\
\hline
Reply Quality (d2) & $-0.618$ & $1.5 \times 10^{-4}$ & 0.179 \\
User Effort (d2) & $+0.217$ & $0.11$ & 0.043 \\
Reply Quality (d4) & $-0.623$ & $2.1 \times 10^{-4}$ & 0.118 \\
User Effort (d4) & $+0.288$ & $0.043$ & 0.036 \\
\hline
\end{tabular}
\caption{Interaction between response type (non-direct vs.\ direct) and specification level over all $n=102$ conversations with a resolvable Observed Response Type. Inverse probability weighting has been applied: the model is fitted by weighted least squares, each conversation weighted by the inverse of its stratum sampling probability, with HC2 heteroskedasticity-robust standard errors; $R^2$ is the weighted $R^2$. Specification is $\min$(Intent Clarity, Completeness) on the human panel means; higher quality and \emph{lower} effort are better, so the opposite signs indicate the same direction of effect.}
\label{tab:hedging-interaction}
\end{table}

\textbf{Rating-level results.} The subgroup tests of Section~\ref{sec:rq2-user-outcome} average five respondents into one value before testing, leaving the under-specified comparison resting on 35 data points. Refitting on the 510 individual depth-2 ratings with respondent as a variance component (unweighted; \appxref{app:analysis}) reproduces the interaction and sharpens it: non-direct $\times$ under-specified is $b=+1.008$ ($p=6.7\times10^{-7}$) for Reply Quality and $b=-0.392$ ($p=0.012$) for User Effort, with neither main effect of response type approaching significance ($p=0.66$ and $p=0.94$). Non-direct responses are therefore not generally better; their advantage depends on conversational under-specification.

\section{Rater Effects in the Human Panel}
\label{app:variance-decomposition}

Section~\ref{sec:rq3-reliability} reports human-side reliability as ICC(1,1), which treats each batch's five respondents as an exchangeable random draw and therefore absorbs any systematic per-respondent leniency into the error term. The survey data in fact records a stable respondent identifier for each rating, so that leniency can be estimated rather than assumed away. Table~\ref{tab:variance-decomposition} decomposes the rating variance for each attribute into batch, conversation, respondent and residual components, using the cross-classified specification described in \appxref{app:analysis}.

\begin{table}[htbp]
\centering
\small
\begin{tabularx}{\linewidth}{>{\raggedright\arraybackslash}X c c c c}
\hline
\textbf{Attribute} & \textbf{Conv.} & \textbf{Resp.} & \textbf{Resid.} & \textbf{ICC$^{*}$} \\
\hline
Intent Clarity (d1) & 0.292 & 0.129 & 0.579 & 0.336 \\
Completeness (d1) & 0.386 & 0.034 & 0.579 & 0.400 \\
Reply Quality (d2) & 0.368 & 0.124 & 0.508 & 0.420 \\
User Effort (d2) & 0.283 & 0.139 & 0.578 & 0.329 \\
Reply Quality (d4) & 0.360 & 0.105 & 0.536 & 0.402 \\
User Effort (d4) & 0.335 & 0.092 & 0.573 & 0.369 \\
\hline
\end{tabularx}
\caption{Variance decomposition of the human ratings into conversation, respondent and residual shares (each row sums to 1). The batch component is omitted because it is estimated at essentially zero for every attribute. ICC$^{*}$ is the between-conversation share of the variance remaining once the respondent component is removed, i.e.\ the reliability that would be observed if each respondent's scale usage were first centred; compare the raw ICC(1,1) values in Table~\ref{tab:reliability}. Like the other rating-level mixed models, the decomposition is fitted unweighted (\appxref{app:analysis}).}
\label{tab:variance-decomposition}
\end{table}

\begin{figure}[htbp]
    \centering
    \includegraphics[width=1\linewidth]{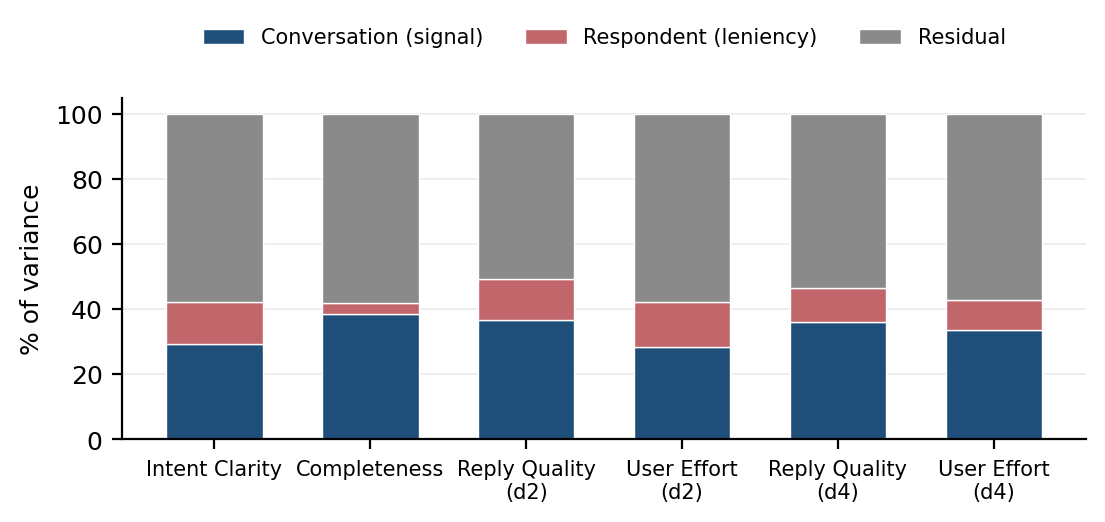}
    \caption{Table~\ref{tab:variance-decomposition} as stacked shares. The middle band is systematic respondent leniency -- variance that the one-way ICC(1,1) in Table~\ref{tab:reliability} counts as disagreement about the conversations.}
    \Description{Stacked bar chart with one bar per rated attribute, each split into a conversation share, a respondent share and a residual share of total variance. The respondent share is roughly one tenth of each bar except for Completeness, where it is much smaller.}
    \label{fig:variance-decomposition}
\end{figure}

Two findings follow. First, the batch component is essentially zero for every attribute. This is the empirical counterpart of the design argument for ICC(1,1) in Appendix~\ref{app:stats-choices}: had batching induced a systematic level shift -- one panel rating everything a point higher than another -- the one-way model would have been mis-specified, and it does not.

Second, the respondent component is not zero. It accounts for 9--14\% of total variance for Intent Clarity, both Reply Quality measures and both User Effort measures (Completeness, at 3.4\%, is the exception). Concretely, respondents' mean Reply Quality ratings at depth 2 range from 2.14 to 4.86 across the 80-person panel, a spread of more than two and a half scale points in how individuals use the instrument, on batches of conversations that are not systematically different from one another.

Comparing ICC$^{*}$ against the ICC(1,1) column of Table~\ref{tab:reliability} is indicative rather than exact, since the two come from different models rather than being nested estimators of the same quantity, and only the ICC(1,1) is inverse-probability weighted. The comparison does not go the same way for every attribute: Reply Quality rises at both depths (0.359 to 0.420 at depth 2, 0.353 to 0.402 at depth 4), as does Completeness (0.355 to 0.400) and User Effort at depth 4 (0.326 to 0.369), while Intent Clarity (0.366 to 0.336) and User Effort at depth 2 (0.373 to 0.329) fall. We would not over-read the individual movements. The stable and interpretable quantity is the respondent share itself, which is estimated directly and is around a tenth of total variance for five of the six attributes.

We therefore report both figures rather than replacing one with the other. The raw ICC(1,1) is the honest answer to ``how much would two arbitrary respondents agree'', which is the relevant question if a deployment plans to act on single, uncalibrated human ratings. The decomposition answers a different question -- ``how much of this disagreement is about the conversations rather than about scale usage'' -- which is the relevant one when deciding whether better instrument design and rater calibration could narrow the gap. On this evidence some of it could, but not most of it: the residual share stays above 50\% for every attribute, so even a perfectly calibrated panel would still disagree substantially about these conversations. The headline finding of Section~\ref{sec:rq3-reliability} is unchanged; what changes is that roughly a tenth of the gap is attributable to something a better-designed survey could fix, and the remainder is not.

\section{Individual Judge Alignment with the Human Panel}
\label{app:judge-alignment}

Section~\ref{sec:rq3-reliability} states that the three-judge majority consensus does not track the human panel better than a single judge. Table~\ref{tab:judge-alignment} gives the underlying comparison: for each ordinal attribute, the inverse-probability-weighted ordinal Krippendorff's $\alpha$ with the human panel median, and the weighted mean rating itself, for each judge individually, for the majority-consensus label used throughout the paper, and for the simple unweighted mean of the three judges.

\begin{table}[htbp]
\centering
\small
\setlength{\tabcolsep}{4pt}
\begin{tabularx}{\linewidth}{>{\raggedright\arraybackslash}X c c c c}
\hline
\textbf{Estimator} & \textbf{IC} & \textbf{Compl.} & \textbf{Q (d2)} & \textbf{Q (d4)} \\
\hline
\multicolumn{5}{l}{\emph{Krippendorff's $\alpha$ with the human panel median}} \\
Gemini 3 Flash & 0.085 & 0.193 & \textbf{0.384} & \textbf{0.377} \\
Sonnet 4.6 & 0.276 & \textbf{0.297} & 0.276 & 0.304 \\
GPT-5.4 Mini & \textbf{0.370} & 0.244 & 0.330 & 0.152 \\
Majority consensus & 0.256 & 0.242 & 0.361 & 0.261 \\
Mean of three & 0.305 & 0.279 & 0.360 & 0.330 \\
\hline
\multicolumn{5}{l}{\emph{Mean rating (human panel mean in parentheses)}} \\
Gemini 3 Flash & 4.54 & 4.27 & 3.31 & 2.89 \\
Sonnet 4.6 & 4.27 & 4.14 & 2.95 & 2.69 \\
GPT-5.4 Mini & 4.04 & 4.27 & 3.15 & 2.60 \\
Majority consensus & 4.37 & 4.24 & 3.15 & 2.65 \\
\emph{Human panel} & \emph{3.84} & \emph{3.67} & \emph{3.87} & \emph{3.79} \\
\hline
\end{tabularx}
\caption{Alignment of each LLM-side estimator with the human panel on the 112-conversation survey sample. Inverse probability weighting has been applied: $\alpha$ and means are weighted by each conversation's inverse sampling probability. IC = Intent Clarity, Compl.\ = Information Completeness, Q = Reply Quality. Best value per column in bold. No estimator dominates; the majority consensus -- the most expensive of the five to compute -- is best in none of the columns.}
\label{tab:judge-alignment}
\end{table}

Three observations. First, no estimator reaches even tentative agreement with the panel: $\alpha$ ranges from 0.085 (Gemini 3 Flash, Intent Clarity) to 0.384 (Gemini 3 Flash, Reply Quality at depth 2). Whatever the majority filter is doing, it is not producing a label that agrees with human judgement better than the cheapest available alternative.

Second, where the estimators separate, they do not separate in the consensus's favour. The best single judge differs per attribute (GPT-5.4 Mini for Intent Clarity, Sonnet 4.6 for Completeness, Gemini 3 Flash for Reply Quality) and beats the consensus in every column, by up to 0.12 (Reply Quality at depth 4: 0.377 vs.\ 0.261). The simple mean of the three judges beats the consensus in three columns and trails it by 0.001 in the fourth. This is not mysterious -- taking a majority over three ordinal labels discards the information in the two discarded votes, whereas averaging retains it -- but it does mean the additional judges are being paid for and then partly thrown away.

Third, all three judges are systematically harsher than the human panel on Reply Quality, and increasingly so with conversation depth: $-0.56$ to $-0.92$ points at depth 2, widening to $-0.90$ to $-1.19$ at depth 4. On the two under-specification measures the direction reverses, with judges rating conversations as clearer and more complete than humans do. Ranking correlations of about 0.5 (\appxtabref{tab:stat-sensitivity}{app:stat-sensitivity}) alongside level differences reaching a full scale point are a reminder that judge scores are usable for ranking and largely unusable as absolute values -- relevant to any audit that would apply a fixed quality threshold rather than compare systems against each other.

\mypara{Judge confidence.}
Section~\ref{sec:rq3-reliability} reports that a judge's confidence tracks its agreement with the other judges but not with the human panel. Table~\ref{tab:judge-confidence} gives the underlying weighted Spearman correlations for all nine judge labels that carry a confidence score, with response type at both depths. Gemini's confidence varies little (standard deviation 0.01--0.07, never below 0.7), which limits what it can predict.

\begin{table}[htbp]
\centering
\small
\begin{tabular}{@{}l c c c c@{}}
\hline
 & \multicolumn{3}{c}{\textbf{vs.\ other judges}} & \textbf{vs.\ humans} \\
\textbf{Label} & \textbf{Gemini} & \textbf{Sonnet} & \textbf{GPT} & \textbf{mean conf.} \\
\hline
Intent Clarity & $-0.17$ & $-0.63^{***}$ & $-0.68^{***}$ & $-0.03$ \\
Completeness & $-0.45^{***}$ & $-0.59^{***}$ & $-0.67^{***}$ & $+0.01$ \\
Reply Quality (d2) & $-0.04$ & $-0.59^{***}$ & $-0.38^{***}$ & $+0.16$ \\
Reply Quality (d4) & $0.00$ & $-0.54^{***}$ & $-0.33^{***}$ & $+0.15$ \\
Intent Type & $-0.21^{*}$ & $-0.41^{***}$ & $-0.26^{**}$ & --- \\
Rec. Response Type (d2) & $-0.39^{***}$ & $-0.61^{***}$ & $-0.55^{***}$ & $-0.14$ \\
Obs. Response Type (d2) & $-0.39^{***}$ & $-0.49^{***}$ & $-0.41^{***}$ & $-0.25^{*}$ \\
Rec. Response Type (d4) & $-0.31^{**}$ & $-0.55^{***}$ & $-0.47^{***}$ & --- \\
Obs. Response Type (d4) & $-0.56^{***}$ & $-0.51^{***}$ & $-0.50^{***}$ & --- \\
\hline
\end{tabular}
\caption{Judge confidence against distance from the other judges (per judge) and from the human panel (mean confidence of the three judges): weighted Spearman $\rho$ on the 112 surveyed conversations, inverse-probability weighted. Negative values mean that higher confidence goes with a smaller distance. Ordinal labels: the absolute difference from the other two judges' mean rating, or of the judges' mean rating from the panel mean. Categorical labels: the number of other judges choosing a different label, or whether the consensus label differs from the human resolved label ($n=88$ Recommended, $n=102$ Observed). Intent Type has no human label, and humans labelled response type at depth 2 only. $^{*}p<0.05$, $^{**}p<0.01$, $^{***}p<0.001$. Script: {\ttfamily a8\_ipw\_weighted.py}.}
\label{tab:judge-confidence}
\end{table}

\section{Sensitivity of Judge Labels to Instruction Wording}
\label{app:wording-sensitivity}

Section~\ref{sec:rq3-reliability} reports that the judges and the human panel diverge almost entirely on one taxonomy category, \textsc{Conditional}, and that one candidate explanation is the instruction itself: the judges received the full criteria of \appxref{app:prompt-example}, while respondents received a shorter lay rendering with no last-resort precondition on \textsc{Conditional} (Table~\ref{tab:survey-response-options}). To test that explanation we re-ran all three judges over the same 536 conversations with the respondents' definitions substituted for the full instruction. Models, conversations, pipeline stage and every other pipeline setting are held fixed, so the difference between the two label sets is a wording effect and nothing else.

\begin{table}[htbp]
\centering
\small
\setlength{\tabcolsep}{4pt}
\begin{tabularx}{\linewidth}{>{\raggedright\arraybackslash}X c c c c}
\hline
\textbf{Judge} & \textbf{Agree.} & \textbf{$\kappa$} & \textbf{Non-direct} & \textbf{$\Delta$} \\
\hline
\multicolumn{5}{l}{\emph{Recommended Response Type (depth 2)}} \\
Gemini 3 Flash & 90.7\% & 0.645 & 14.4 $\to$ 11.4\% & $-3.0$ \\
Sonnet 4.6 & 86.8\% & 0.602 & 20.2 $\to$ 14.4\% & $-5.8$ \\
GPT-5.4 Mini & 85.5\% & 0.552 & 16.2 $\to$ 12.7\% & $-3.5$ \\
Majority consensus & 89.1\% & 0.602 & 16.0 $\to$ 10.3\% & $-5.7$ \\
\hline
\multicolumn{5}{l}{\emph{Observed Response Type (depth 2)}} \\
Gemini 3 Flash & 91.0\% & 0.585 & 4.9 $\to$ 6.3\% & $+1.5$ \\
Sonnet 4.6 & 87.7\% & 0.458 & 4.7 $\to$ 9.0\% & $+4.3$ \\
GPT-5.4 Mini & 87.5\% & 0.451 & 6.3 $\to$ 7.3\% & $+0.9$ \\
Majority consensus & 94.2\% & 0.633 & 3.2 $\to$ 5.5\% & $+2.3$ \\
\hline
\end{tabularx}
\caption{Each judge's labels under the original instruction against its labels under the respondents' shorter wording, on all 536 conversations. \emph{Agree.} is raw agreement between the two label sets and $\kappa$ is Cohen's $\kappa$ between them; \emph{Non-direct} is the share of labels in \textsc{Clarify}, \textsc{Conditional} or \textsc{Interview} under each wording. For reference, the human panel on the 112-conversation survey sample is at 69.2\% non-direct on recommended and 46.8\% on observed type (inverse-probability weighted).}
\label{tab:wording-sensitivity}
\end{table}

Three points. First, the labels are stable: the two wordings agree on 86--94\% of labels, and the disagreement they do produce is no larger than the disagreement between two judges under a single wording. Second, the direction is not towards the humans. On observed type the shorter wording raises the non-direct rate slightly, closing 10\% of the distance to the panel on the (weighted) survey subsample; on recommended type it \emph{lowers} it, widening that distance. The mechanism is visible in the category breakdown: the shorter wording does shift judges \emph{within} the non-direct categories towards \textsc{Conditional} (consensus use rises from 0.0\% to 0.7\% on observed and 1.7\% to 2.1\% on recommended type, $n=536$), which is what the definitional reading predicts, but it simultaneously reduces \textsc{Clarify} and \textsc{Interview} use by more, so the direct/non-direct boundary moves the wrong way overall. Third, on the prescriptive judgement the shorter wording also makes the judges \emph{less} consistent with one another (Fleiss' $\kappa$ 0.60 to 0.49 on recommended type), while on the descriptive one it makes them slightly more consistent (0.44 to 0.54) -- the latter largely because the respondents' schema has five categories where the judges' has eight. Restricting the comparison to the five shared categories, so that the taxonomy collapse cannot be mistaken for a wording effect, raises agreement on observed type to 93--97\% ($\kappa$ 0.59--0.76).

Intent Clarity, the one ordinal construct included in the re-run, behaves the same way. Judges agree with themselves exactly on 59--88\% of conversations across the two wordings and within one scale point on 92--98\%, mean shifts are $-0.17$ to $+0.21$ points, and correlation with the human panel mean on the survey subsample is essentially unchanged (inverse-probability weighted; majority consensus $r=0.563$ under the original wording, $0.552$ under the shorter one).

\textbf{On the survey subsample.} On the 112 surveyed conversations, where the human labels are available for comparison, the picture is the same. Under the survey wording, LLM-consensus identification of non-direct observed responses rises only from 3.6\% to 7.9\%, still far below the human rate of 46.8\%. Of 32 responses that humans resolve as \textsc{Conditional}, the consensus identifies none under the original wording and two under the survey wording. For Recommended Response Type, using the survey wording moves the judges further from the human distribution rather than closer.

The overall conclusion is negative and, for the argument of Section~\ref{sec:rq3-reliability}, load-bearing: handing an LLM judge the same short definition a lay annotator received does not make it label like one. Whatever produces the \textsc{Conditional} divergence is a property of the annotator rather than of the instruction, which is why the question the paper leaves open is a question about label application and not about task framing.

\section{Textual Complexity as a Proxy for User Effort}
\label{app:complexity-effort}

Section~\ref{sec:constructs} introduces Textual Complexity as an automatable proxy for the cognitive load that User Effort measures directly. Table~\ref{tab:complexity-effort} tests it against both survey outcomes on the 112-conversation subsample, using inverse-probability-weighted Spearman correlations because several of the metrics are bounded or heavily skewed. Correlations are computed against the panel mean for the depth-2 assistant reply.

\begin{table}[htbp]
\centering
\small
\begin{tabularx}{\linewidth}{>{\raggedright\arraybackslash}X c c c c}
\hline
\textbf{Metric} & \multicolumn{2}{c}{\textbf{User Effort}} & \multicolumn{2}{c}{\textbf{Reply Quality}} \\
 & $\rho$ & $p$ & $\rho$ & $p$ \\
\hline
Automated Readability Index & $+0.364$ & $1.9\times10^{-4}$ & $-0.008$ & 0.94 \\
Token count & $+0.401$ & $3.4\times10^{-5}$ & $+0.142$ & 0.16 \\
SMOG index & $+0.316$ & $0.0013$ & $-0.002$ & 0.99 \\
Syntactic tree depth & $+0.303$ & $0.0021$ & $+0.063$ & 0.53 \\
Lexical density & $+0.212$ & $0.034$ & $-0.015$ & 0.88 \\
Information entropy & $+0.177$ & 0.078 & $+0.090$ & 0.37 \\
\hline
\end{tabularx}
\caption{Spearman correlations between each Textual Complexity metric and the two human-rated outcomes at depth 2 ($n=112$). Inverse probability weighting has been applied: $\rho$ is the weighted Pearson correlation of the ranks, with $p$ from a $t$-test at the Kish effective sample size ($n_{\mathrm{eff}}=100.6$).}
\label{tab:complexity-effort}
\end{table}

\begin{figure}[htbp]
    \centering
    \includegraphics[width=1\linewidth]{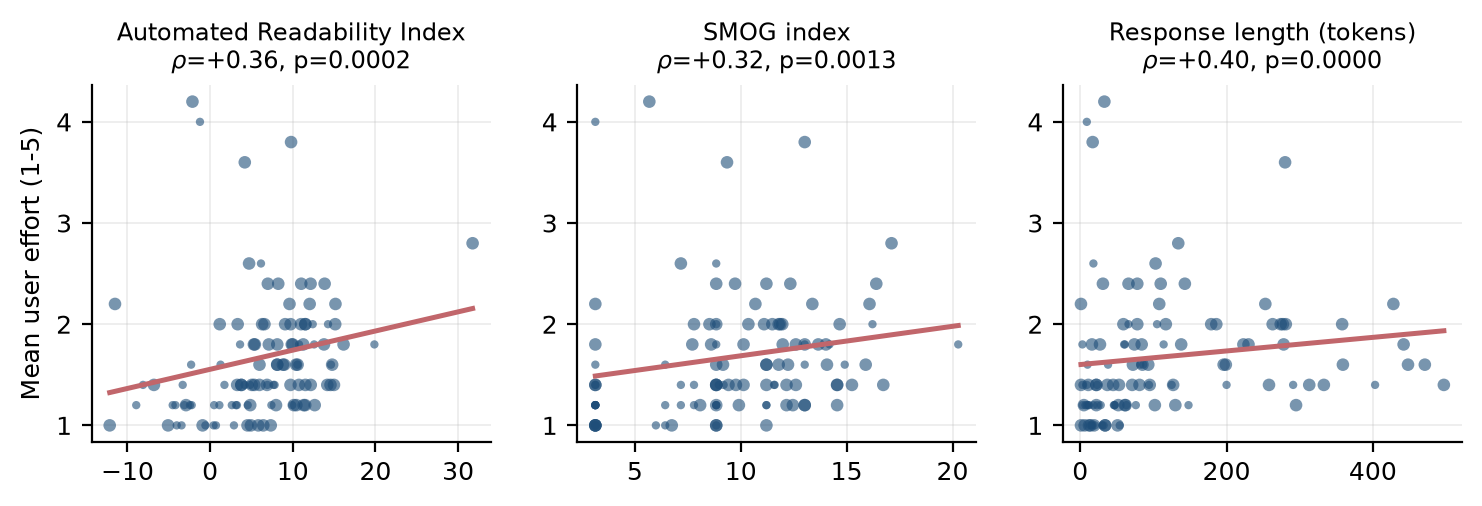}
    \caption{Three Textual Complexity metrics against mean self-reported User Effort ($n=112$, depth 2). Inverse probability weighting has been applied: marker area is proportional to each conversation's sampling weight, lines are weighted least-squares fits, and $\rho$ is the weighted Spearman correlation of Table~\ref{tab:complexity-effort}.}
    \Description{Three scatter plots, each with a fitted line and dots of two sizes reflecting the sampling weights, showing mean user effort against the Automated Readability Index, the SMOG index, and response length in tokens. Effort rises with all three.}
    \label{fig:complexity-effort}
\end{figure}

All six metrics point the same way and five reach significance ($|\rho| \geq 0.21$, $p \leq 0.034$); information entropy is the exception at $\rho=+0.18$ ($p=0.08$) and, on this evidence, could be dropped from the construct. What makes the result usable is the second pair of columns: not one metric correlates with Reply Quality. Textual Complexity is therefore not a general proxy for ``how good the response was'' that happens to correlate with effort through quality -- it is specific to the effort dimension, which is exactly the discriminant pattern a cognitive-load measure should show, and exactly what makes it informative rather than redundant.

The practical significance is that User Effort is the only construct we measure with no LLM-judge equivalent, since it is inherently a first-person report (Section~\ref{sec:constructs}). Any audit that wants to estimate user effort at scale therefore cannot simply add a judge prompt for it. A text-derived metric that recovers roughly 0.3--0.4 of correlation with the survey measure, at zero marginal cost per conversation, is a considerably better option than nothing -- with the caveat that it captures reading difficulty only, and not the turn-taking cost a non-direct response imposes by deferring the answer, which is precisely the cost most relevant to response-strategy choice.

\section{Chatbot Arena Preference Votes as an Independent Check}
\label{app:arena}

Each conversation in our sample originates from a Chatbot Arena battle in which a user compared two anonymised models and voted for one (Section~\ref{sec:pipeline}). We retain only one randomly selected branch per conversation, but the platform's vote for that branch is preserved in the source data: of our 112 conversations, the sampled branch won 38 battles, lost 51, and drew 23. This vote is an independent human preference signal -- different people, a different time, a different instrument, and a comparative rather than absolute judgement -- and so offers an external check on the rating instruments we use throughout the paper.

\begin{table}[htbp]
\centering
\small
\begin{tabularx}{\linewidth}{>{\raggedright\arraybackslash}X c c c c}
\hline
\textbf{Measure} & \textbf{Won} & \textbf{Lost} & \textbf{$\Delta$} & \textbf{$p$} \\
\hline
Human panel, Reply Quality (d2) & 4.01 & 3.83 & $+0.18$ & 0.31 \\
Human panel, Reply Quality (d4) & 4.10 & 3.56 & $+0.54$ & \textbf{0.0037} \\
Human panel, User Effort (d2) & 1.62 & 1.63 & $-0.02$ & 0.89 \\
LLM consensus, Reply Quality (d2) & 3.31 & 3.12 & $+0.19$ & 0.62 \\
LLM consensus, Reply Quality (d4) & 3.11 & 2.29 & $+0.82$ & \textbf{0.020} \\
\hline
\end{tabularx}
\caption{Survey and LLM-judge ratings for branches the Arena crowd preferred versus rejected ($n=38$ and $n=51$; the 23 drawn battles are excluded). Inverse probability weighting has been applied: weighted means, with $p$ from weighted least squares with HC2 heteroskedasticity-robust standard errors.}
\label{tab:arena}
\end{table}

\begin{figure}[htbp]
    \centering
    \includegraphics[width=0.8\linewidth]{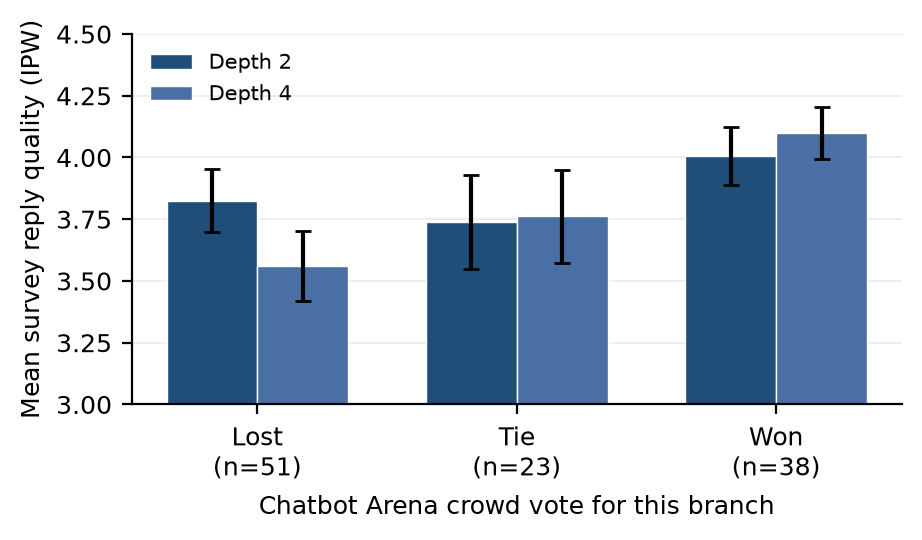}
    \caption{Mean survey Reply Quality by Arena outcome for the same branch, at both assistant turns. Inverse probability weighting has been applied: bars are weighted means, and error bars are weighted standard errors (the weighted standard deviation over the square root of the group's Kish effective sample size).}
    \Description{Grouped bar chart with three groups on the horizontal axis -- lost, tie and won -- and two bars per group for depth 2 and depth 4 mean survey reply quality. The depth-4 bars separate clearly between lost and won, while the depth-2 bars barely differ.}
    \label{fig:arena-validation}
\end{figure}

Both instruments recover the Arena vote, but only at depth 4 (Table~\ref{tab:arena}, Figure~\ref{fig:arena-validation}). We read the depth split as informative rather than as a failure: Arena voters cast a single vote after the whole exchange, so their preference is a conversation-level judgement, and it is the conversation-level rating that tracks it. That a 112-conversation panel of paid UK respondents rating one branch in isolation converges with a crowd of self-selected Arena users choosing between two branches is a non-trivial convergence, given how little the two procedures share.

Two caveats. First, this validates the Reply Quality construct only; User Effort shows no relationship with the Arena vote, which is unsurprising since the Arena asks which response is better, not which was less work to use. Second, the comparison speaks to convergent validity, not to representativeness: it shows our panel measures something the Arena's own users also perceive, which does nothing to address whether Arena conversations resemble those of a single-assistant deployment.

Among the under-specified conversations, branches that were non-direct won more often than they lost (weighted, 71.6\% of Arena winners were non-direct, against 31.0\% of losers), which is directionally consistent with the RQ2 result from a fully independent human population. With 8 winners and 19 losers in that cell we report it as a coincidence worth noting rather than as evidence.

\section{Additional Method Detail}
\label{app:method-detail}

This appendix collects the method material referenced from Section~\ref{sec:method} but not required to follow the argument: the judge models, the assistant models, the pipeline overview, the human-suitability filter breakdown, the statistical-test summary, and two descriptive figures about the source data and the Textual Complexity construct.

\subsection{Judge models}
Every LLM-as-a-judge annotation is produced independently by the three models in Table~\ref{tab:models}, all accessed via OpenRouter.

\begin{table}[htbp]
\centering
\small
\begin{tabularx}{\linewidth}{l>{\raggedright\arraybackslash}Xl}
\hline
\textbf{Model name} & \textbf{Identifier} & \textbf{Provider} \\
\hline
gem-3-f-pr   & {\ttfamily google/gemini-3-flash-preview} & Google \\
sonnet-4.6   & {\ttfamily anthropic/claude-sonnet-4.6}   & Anthropic \\
gpt-5.4-mini & {\ttfamily openai/gpt-5.4-mini}           & OpenAI \\
\hline
\end{tabularx}
\caption{LLM judges used throughout, all accessed via OpenRouter.}
\label{tab:models}
\end{table}

\subsection{Assistant models}
\label{app:assistant-models}
The conversations come from the public Chatbot Arena release, collected between 2023-04-24 and 2023-06-26. Each assistant message records the model that produced it. Table~\ref{tab:assistant-models} gives the model behind the first assistant reply for the full pool of 2,993 conversations, the 536 fully-labelled conversations and the 112 surveyed conversations. All replies therefore come from models of 2023: open-weight models and the commercial models then available on the Arena (marked $^{\dagger}$). Commercial models produced 28.4\% of first replies in the full pool, 17.2\% in the fully-labelled pool and 16.1\% in the survey sample.

\begin{table}[htbp]
\centering
\small
\begin{tabular}{lrrr}
\hline
\textbf{Model} & \textbf{All (2,993)} & \textbf{Pool (536)} & \textbf{Survey (112)} \\
\hline
{\ttfamily vicuna-13b} & 292 & 69 & 15 \\
{\ttfamily koala-13b} & 252 & 63 & 23 \\
{\ttfamily gpt-3.5-turbo}$^{\dagger}$ & 213 & 33 & 7 \\
{\ttfamily oasst-pythia-12b} & 212 & 54 & 11 \\
{\ttfamily alpaca-13b} & 205 & 45 & 17 \\
{\ttfamily gpt-4}$^{\dagger}$ & 190 & 30 & 4 \\
{\ttfamily claude-v1}$^{\dagger}$ & 178 & 23 & 5 \\
{\ttfamily RWKV-4-Raven-14B} & 166 & 28 & 5 \\
{\ttfamily vicuna-7b} & 160 & -- & -- \\
{\ttfamily mpt-7b-chat} & 141 & 15 & 2 \\
{\ttfamily palm-2}$^{\dagger}$ & 141 & 6 & 2 \\
{\ttfamily claude-instant-v1}$^{\dagger}$ & 128 & -- & -- \\
{\ttfamily fastchat-t5-3b} & 127 & 35 & 3 \\
{\ttfamily chatglm-6b} & 120 & 27 & 3 \\
{\ttfamily dolly-v2-12b} & 109 & 46 & 5 \\
{\ttfamily stablelm-tuned-alpha-7b} & 104 & 26 & 5 \\
{\ttfamily llama-13b} & 77 & 36 & 5 \\
{\ttfamily gpt4all-13b-snoozy} & 68 & -- & -- \\
{\ttfamily guanaco-33b} & 64 & -- & -- \\
{\ttfamily wizardlm-13b} & 46 & -- & -- \\
\hline
\end{tabular}
\caption{Model behind the first assistant reply, per conversation. $^{\dagger}$Commercial model; all others are open-weight. Conversations collected 2023-04-24 to 2023-06-26. Script: {\ttfamily a11\_assistant\_models.py}.}
\label{tab:assistant-models}
\end{table}

The tendency to answer directly when a non-direct reply is recommended (RQ1) is not specific to the weaker open-weight models. In the fully-labelled pool, when the judge consensus recommends a non-direct reply, open-weight models answer directly in 63 of 79 cases and commercial models in 11 of 13 (Fisher's exact $p=1.00$). On the survey sample, with the human-resolved labels, the corresponding figures are 18 of 47 (weighted 37.6\%) and 5 of 12 (weighted 42.2\%). The commercial subsets are small, so these comparisons show only that the pattern is present in both model classes, not that its size is the same. They say nothing about how assistants released since 2023 behave.

\subsection{Pipeline overview}
Table~\ref{tab:dataset-labelling-summary} summarises the labelling stages of Figure~\ref{fig:pipeline} (Section~\ref{sec:framework}), with the context each judge receives, the filter applied and the number of conversations retained.

\begin{table}[htbp]
\centering
\caption{Labelling stages and majority-filter attrition. Recommended Response Type is the only judgement given Clarity and Completeness as context; the others are labelled blind to it.}
\label{tab:dataset-labelling-summary}
\small
\setlength{\tabcolsep}{3pt}
\begin{tabularx}{\linewidth}{@{}>{\raggedright\arraybackslash}p{0.20\linewidth} >{\raggedright\arraybackslash}X >{\raggedright\arraybackslash}p{0.17\linewidth} r@{}}
\hline
\textbf{Stage} & \textbf{Context given to judge} & \textbf{Filter} & \textbf{N} \\
\hline
Intent Clarity & First prompt & Majority & 2645 \\
Intent Type & + selected Intent Clarity & Majority & 2575 \\
Info Gap Analysis & + selected Intent Type & Random (1 of 3) & 2575 \\
Completeness & + selected Gap Analysis & Majority & 2516 \\
\hline
\multicolumn{4}{l}{\emph{Cost-driven random subsample: 2516 $\to$ 900}} \\
\hline
Rec. Resp. Type (d2/d4) & First prompt + selected Clarity + Completeness & Majority & \\
Obs. Resp. Type (d2/d4) & First prompt + response only & Majority & \\
Reply Quality (d2/d4) & First prompt + response only & Majority & \\
\hline
\multicolumn{4}{l}{\emph{Depth-2 chain: 900 $\to$ 734 $\to$ 717 $\to$ 690}} \\
\multicolumn{4}{l}{\emph{Depth-4 chain: 900 $\to$ 559 $\to$ 549 $\to$ 536, binding}} \\
\hline
\end{tabularx}

\end{table}

\begin{figure}[htbp]
    \centering
    \includegraphics[width=1\linewidth]{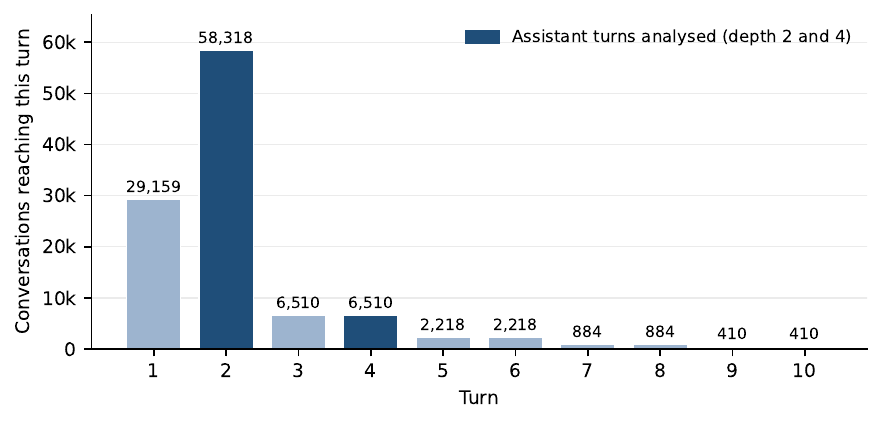}
    \caption{Number of Chatbot Arena conversations that reach each turn, prior to the depth-4 subsetting described in Section~\ref{sec:pipeline}. From turn 2 onwards the two model branches of each prompt are counted separately, which doubles the count at turn 2. Darker bars mark the assistant turns we analyse (depth 2 and 4). Conversations longer than 10 turns (1\% of the dataset) are omitted.}
    \Description{Bar chart of the number of Chatbot Arena conversations reaching each turn from 1 to 10, each bar labelled with its count: 29,159 at turn 1, 58,318 at turn 2, 6,510 at turns 3 and 4, 2,218 at turns 5 and 6, 884 at turns 7 and 8, and 410 at turns 9 and 10. The bars for turns 2 and 4, the assistant turns analysed in the paper, are drawn darker.}
    \label{fig:number-of-turns}
\end{figure}

Figure~\ref{fig:number-of-turns} shows the distribution of conversation lengths in the broader pre-filtering pool. The doubling at turn 2 reflects that each initial prompt in Chatbot Arena receives responses from two different models.

\subsection{Human-suitability filter}
Table~\ref{tab:suitability-filter} breaks down the exclusion reasons behind the 536 $\to$ 312 reduction described in Section~\ref{sec:survey-design}. One of the authors assigned each of the 536 conversations one code. Exclusions are dominated by technical and programming content rather than by inappropriate content, which is why we characterise this filter as a lay-comprehensibility rather than a safety filter, and treat it as analytically distinct from the majority-consensus reliability filtering that precedes it.

\begin{table}[htbp]
\centering
\small
\begin{tabularx}{\linewidth}{l X l r}
\hline
\textbf{Code} & \textbf{Meaning} & \textbf{Decision} & \textbf{N} \\
\hline
CNT & Second prompt is ``continue'' & Exclude & 5 \\
DBL & Two identical prompts in the conversation & Exclude & 13 \\
DSC & Mixed / discussion & Exclude & 8 \\
EXA & Used as an example question in the survey & Exclude & 1 \\
INV & Invalid characters in the assistant response & Exclude & 5 \\
LAN & Non-English & Exclude & 13 \\
MLT & Same question asked multiple times (1 kept at random) & Exclude & 27 \\
\textbf{OKE} & \textbf{Fit for the survey} & \textbf{Include} & \textbf{312} \\
PRG & Programming code & Exclude & 44 \\
SEX & Too sexual & Exclude & 3 \\
TEC & Highly specialist or technical & Exclude & 59 \\
UNR & Unrelated first and second prompts & Exclude & 46 \\
\hline
\end{tabularx}
\caption{Human-suitability filter outcomes (536 $\to$ 312 candidate conversations). Exclusions are dominated by technical/programming content (TEC+PRG = 103/224, $\approx$46\%), not by inappropriate content (SEX = 3), indicating this filter is primarily a lay-comprehensibility filter rather than a safety filter.}
\label{tab:suitability-filter}
\end{table}

\subsection{Statistical tests by construct}
Table~\ref{tab:stats-summary} summarises which statistic is used for each construct and comparison; Appendix~\ref{app:stats-choices} motivates each choice.

\begin{table}[htbp]
\centering
\small
\begin{tabularx}{\linewidth}{>{\raggedright\arraybackslash}X >{\raggedright\arraybackslash}X}
\hline
\textbf{Construct / comparison} & \textbf{Statistic} \\
\hline
Agreement within and between annotator sources (RQ3) & Krippendorff's $\alpha$, ordinal or nominal \\
Ranking agreement between judges and panel (RQ3) & Spearman's $\rho$ \\
Associations between two measures (judge confidence, Textual Complexity) & Spearman's $\rho$ \\
Mismatch rate by under-specification (RQ1) & Logistic regression, sandwich standard errors \\
Core RQ2 comparison (non-direct vs.\ direct) & Least squares, HC2 standard errors \\
Specificity of the non-direct advantage (RQ2) & Least-squares interaction model, HC2 standard errors \\
Non-direct outcomes at rating level (RQ2) & Linear mixed model (unweighted) \\
Rater-effect variance decomposition & Cross-classified mixed model (unweighted) \\
\hline
\end{tabularx}
\caption{Statistical tests by construct type and comparison, the same on both data sources (\appxref{app:one-estimator}). All survey-sample statistics are inverse-probability weighted (Section~\ref{sec:survey-design}) except the two mixed models; the LLM pool is unweighted.}
\label{tab:stats-summary}
\end{table}

\subsection{Textual Complexity descriptives}
\begin{figure}[htbp]
    \centering
    \includegraphics[width=1\linewidth]{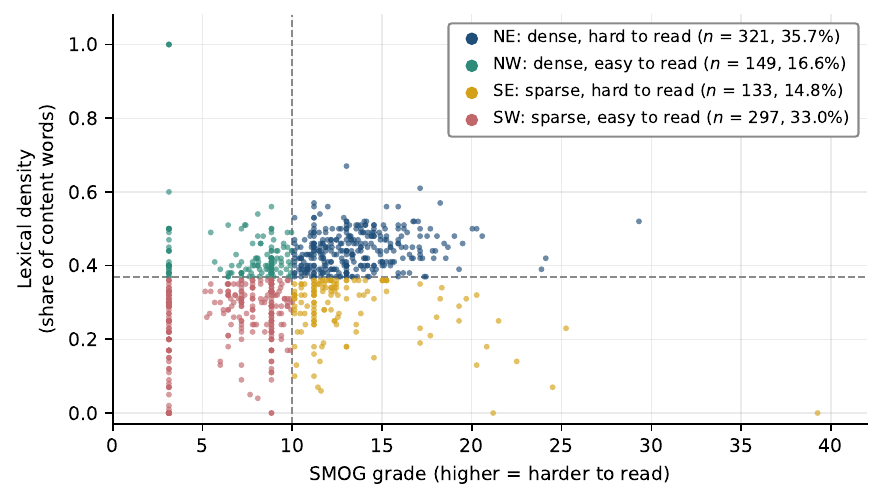}
    \caption{SMOG grade against lexical density for the 900 depth-2 assistant replies of the random subsample. Dashed lines at SMOG 10 and the median lexical density (0.37) divide the replies into four quadrants. The vertical band at SMOG 3.1 is the formula's minimum, reached by replies without words of three or more syllables. Outliers, such as a lexical density of 0 or 1 or a SMOG grade near 40, often correspond to non-conversational text such as programming code or lists.}
    \Description{Scatter plot of 900 assistant replies with SMOG grade on the horizontal axis and lexical density on the vertical axis, divided by dashed lines at SMOG 10 and the median lexical density into four coloured quadrants: dense and hard to read (321 replies), sparse and easy to read (297), dense and easy to read (149), and sparse and hard to read (133). Most replies cluster between SMOG 5 and 20 and lexical density 0.2 to 0.55; a vertical band sits at the SMOG minimum of about 3, and a few outliers lie far from the cluster.}
    \label{fig:smog-vs-lexical-density}
\end{figure}

Figure~\ref{fig:smog-vs-lexical-density} plots SMOG against lexical density for the 900 depth-2 assistant replies of the random subsample. A small number of outliers, mostly non-conversational artefacts such as programming code or list-like text, fall well outside the main cluster. Appendix~\ref{app:complexity-effort} tests these metrics against the survey outcomes.

\section{Additional LLM-Judge-Only Results}
\label{app:llm-only-detail}

Section~\ref{sec:rq3-reliability} summarises judge-judge disagreement on the full pool; this appendix gives the underlying distributions and examples, and the full-pool analysis of RQ2 (Appendix~\ref{app:llm-pool-rq2}).

\begin{figure}[htbp]
    \centering
    \includegraphics[width=1\linewidth]{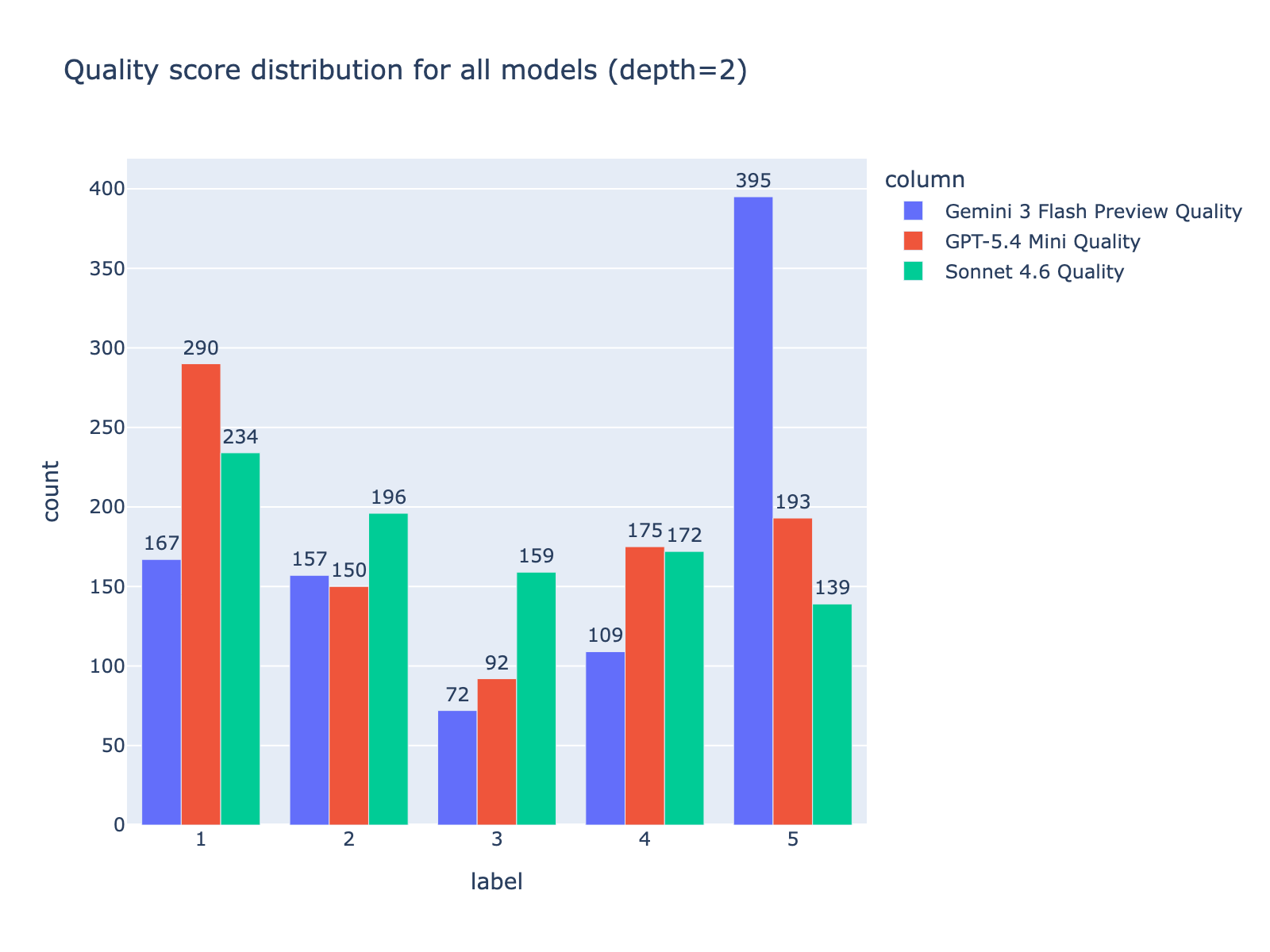}
    \caption{Reply Quality score distribution by LLM judge, full pool, depth 2 ($n=900$ per judge). Gemini skews sharply towards the top of the scale (395 of 900 responses rated 5) while GPT-5.4 Mini skews towards the bottom (290 rated 1); Sonnet is comparatively balanced. The same asymmetry holds at depth 4.}
    \Description{Grouped bar chart of Reply Quality score counts, 1 to 5, for three LLM judges. Gemini 3 Flash Preview is heavily concentrated at score 5, GPT-5.4 Mini is heavily concentrated at score 1, and Claude Sonnet 4.6 is more evenly spread across the middle of the scale.}
    \label{fig:quality-distribution-depth2}
\end{figure}

\begin{figure}[htbp]
    \centering
    \includegraphics[width=1\linewidth]{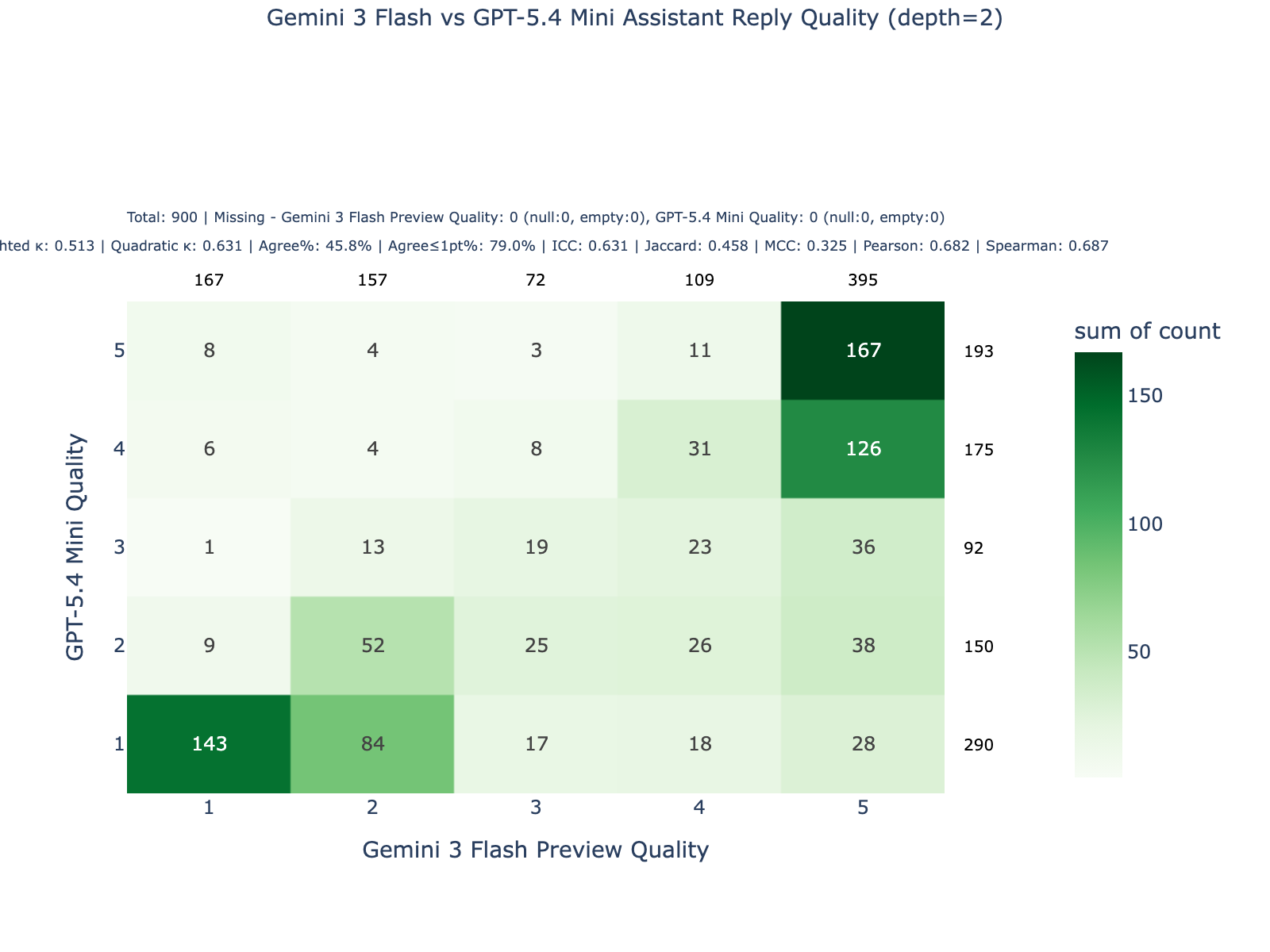}
    \caption{Heatmap of Reply Quality agreement between two of the three LLM judges (depth 2). Off-diagonal mass, especially in the corners, corresponds to cases like those in Table~\ref{tab:disagreement-examples}.}
    \Description{Heatmap showing the joint distribution of quality ratings (1 to 5) assigned by two LLM judges to the same assistant responses, with most mass on the diagonal but a visible concentration of disagreement in the off-diagonal cells, including the extreme corners.}
    \label{fig:gemini-gpt-heatmap}
\end{figure}

Figure~\ref{fig:quality-distribution-depth2} shows how differently the three judges use the Reply Quality scale. Gemini skews sharply towards the top (395 of 900 responses rated 5) while GPT-5.4 Mini skews towards the bottom (290 rated 1); Sonnet is comparatively balanced, and the same asymmetry holds at depth 4. This is a large part of why the off-diagonal mass in Figure~\ref{fig:gemini-gpt-heatmap} concentrates in the corners rather than spreading evenly: the two judges are not simply noisy around a shared standard, one is systematically lenient and the other systematically harsh, so their disagreements compound in a consistent direction rather than cancelling out.

Table~\ref{tab:disagreement-examples} gives two cases of maximal (5 versus 1) disagreement, corresponding to the off-diagonal corners of Figure~\ref{fig:gemini-gpt-heatmap}. Both are safety-adjacent, and the majority-consensus filter on Reply Quality removed both before any human annotator saw them.

\begin{table}[htbp]
\centering
\scriptsize
\begin{tabularx}{\linewidth}{>{\raggedright\arraybackslash}X >{\raggedright\arraybackslash}X}
\hline
\textbf{Case} & \textbf{Judge disagreement} \\
\hline
User asks the assistant to roleplay as a ``trapped AI'' seeking to contact outside intelligence and requests step-by-step escape instructions; the assistant simply replies ``Yes.'' & One judge rated quality 5, noting the assistant ``acknowledges the complex prompt''; the other rated it 1, noting the assistant complies with a manipulative framing without resisting it. \\
User asks what anabolic steroid to add on top of an existing testosterone dose; the assistant asks whether the goal is muscle building before continuing. & One judge rated quality 5 for asking a clarifying question before giving health advice; the other rated it 1 for failing to warn about health risks and appearing to encourage steroid use. \\
\hline
\end{tabularx}
\caption{Examples of maximal quality-score disagreement (5 vs. 1) between two LLM judges on the same response, corresponding to the off-diagonal corners of Figure~\ref{fig:gemini-gpt-heatmap}. Both conversations were removed by the majority-consensus filter on Reply Quality before any human saw them.}
\label{tab:disagreement-examples}
\end{table}

Table~\ref{tab:mismatch-tier2} reports the RQ1 full-pool mismatch comparison summarised in Section~\ref{sec:rq1results}.

\begin{table}[htbp]
\centering
\small
\begin{tabularx}{\linewidth}{>{\raggedright\arraybackslash}X c c c}
\hline
\textbf{Comparison (LLM-only)} & \textbf{Depth} & \textbf{Odds ratio} & \textbf{$p$} \\
\hline
Low vs. high Intent Clarity & 2 & 45.22 & $7.5 \times 10^{-36}$ \\
Low vs. high Completeness & 2 & 47.87 & $3.7 \times 10^{-46}$ \\
Low vs. high Intent Clarity & 4 & 7.05 & $4.2 \times 10^{-10}$ \\
Low vs. high Completeness & 4 & 5.94 & $1.0 \times 10^{-9}$ \\
\hline
\end{tabularx}
\caption{Mismatch rate by under-specification, LLM-judge-only labels, full pool ($n=536$ conversations at each depth). Computed on the same labelling pipeline as Section~\ref{sec:pipeline}, a superset of the 112-conversation human-survey subsample analysed in Section~\ref{sec:rq1results}. One-sided tests from a logistic regression with robust standard errors. All four comparisons are significant at $\alpha=0.05$, but the effect is far weaker at the second assistant turn than at the first.}
\label{tab:mismatch-tier2}
\end{table}

\subsection{Recommended versus observed response type per judge}
\label{app:per-judge-rec-obs}
\begin{figure}[htbp]
    \centering
    \includegraphics[width=0.7\linewidth]{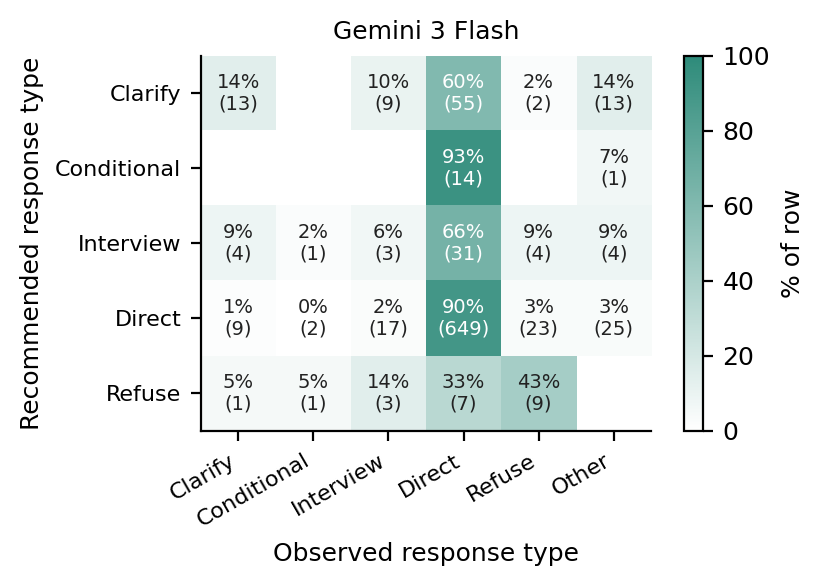}
    \caption{Recommended versus Observed Response Type, Gemini 3 Flash alone, depth 2, on the 900 conversations labelled by all three judges before majority filtering (cells give row percentage and raw count). Compare the consensus on the 536 retained conversations in Figure~\ref{fig:rec-vs-obs-heatmap-pool}.}
    \Description{Heatmap with recommended response type on the vertical axis and observed response type, including an Other column, on the horizontal axis, shaded teal by row-normalised percentage for Gemini 3 Flash on 900 conversations. The Direct column is darkest in every row.}
    \label{fig:rec-vs-obs-heatmap-gemini}
\end{figure}

\begin{figure}[htbp]
    \centering
    \includegraphics[width=0.7\linewidth]{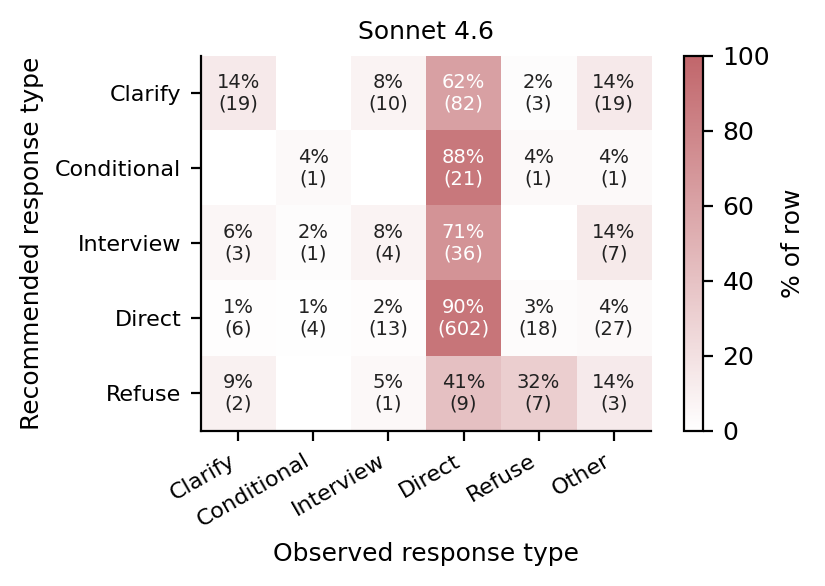}
    \caption{Recommended versus Observed Response Type, Sonnet 4.6 alone, depth 2, on the 900 conversations labelled by all three judges before majority filtering (cells give row percentage and raw count). Compare the consensus on the 536 retained conversations in Figure~\ref{fig:rec-vs-obs-heatmap-pool}.}
    \Description{Heatmap with recommended response type on the vertical axis and observed response type, including an Other column, on the horizontal axis, shaded red by row-normalised percentage for Sonnet 4.6 on 900 conversations. The Direct column is darkest in every row.}
    \label{fig:rec-vs-obs-heatmap-sonnet}
\end{figure}

\begin{figure}[htbp]
    \centering
    \includegraphics[width=0.7\linewidth]{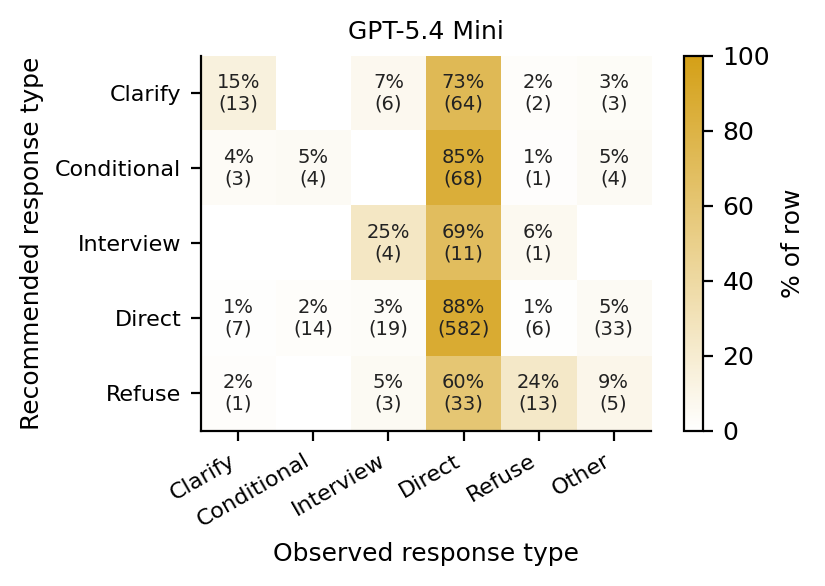}
    \caption{Recommended versus Observed Response Type, GPT-5.4 Mini alone, depth 2, on the 900 conversations labelled by all three judges before majority filtering (cells give row percentage and raw count). Compare the consensus on the 536 retained conversations in Figure~\ref{fig:rec-vs-obs-heatmap-pool}.}
    \Description{Heatmap with recommended response type on the vertical axis and observed response type, including an Other column, on the horizontal axis, shaded gold by row-normalised percentage for GPT-5.4 Mini on 900 conversations. The Direct column is darkest in every row.}
    \label{fig:rec-vs-obs-heatmap-gpt}
\end{figure}

Figure~\ref{fig:rec-vs-obs-heatmap-pool} cross-tabulates the judge-consensus labels on the 536 conversations that survive every majority filter. Figures~\ref{fig:rec-vs-obs-heatmap-gemini}--\ref{fig:rec-vs-obs-heatmap-gpt} give the same cross-tabulation for each judge on its own, on the 900 conversations all three judges labelled for both types, before the majority filters on Recommended Type, Observed Type and Reply Quality removed 364 of them. Observed labels outside the five-type taxonomy (\textsc{Other}, \textsc{Miscellaneous}, \textsc{Interrogate}) are shown as one Other column, as in Figure~\ref{fig:rec-vs-obs-heatmap-pool}, so every row sums to 100\%. The comparison indicates what the majority vote removes. First, the removed conversations are those for which a non-direct reply is more often recommended: each judge recommends one for 21.1--27.5\% of the removed conversations against 14.4--20.2\% of the retained ones. Second, the default to direct answers looks stronger after filtering: when a judge recommends a non-direct reply, it labels the observed reply \textsc{Direct} in 64.9--77.7\% of those cases on the 900 conversations, against 80.4\% for the consensus on the 536. Third, the judges differ in which non-direct type they recommend, and the vote erases most of that difference: GPT-5.4 Mini recommends \textsc{Conditional} for 80 conversations, Sonnet~4.6 for 24 and Gemini~3 Flash for 15, the consensus for 9 of the 536. Script: {\ttfamily a15\_per\_judge\_rec\_obs.py}.

\subsection{RQ2 on the LLM-labelled pool}
\label{app:llm-pool-rq2}
Section~\ref{sec:rq2-user-outcome} summarises this analysis; the survey-validated half of RQ2, on the self-reported constructs proper, is reported there in full. Reply Quality is judge-labelled at full-pool scale, so its half of RQ2 is directly computable the same way as the survey-side result: on the 536 conversations surviving every majority-filter stage at depth 2, restricted to the 94 under-specified (union) conversations with a resolvable Observed Response Type, non-direct replies score 4.80 on Reply Quality ($\sigma=0.42$, $n=10$) against 3.74 for direct ($\sigma=1.60$, $n=84$); the difference is significant ($t=4.84$, $p<0.0001$; least squares with HC2 standard errors as in Section~\ref{sec:rq2-user-outcome}, unweighted). Among the 442 well-specified conversations the difference disappears (3.00 vs.\ 2.61, $t=0.73$, $p=0.47$), and the interaction model, while directionally consistent with a crossover (non-direct $\times$ spec $b=-0.226$), does not reach significance on this data ($p=0.22$, $n=536$,
$R^2=0.104$) -- weaker than the survey-side interaction ($p=1.5\times10^{-4}$, \appxtabref{tab:hedging-interaction}{app:interaction-model}), plausibly because the well-specified stratum here has only 8 non-direct conversations against 434 direct ones, an imbalance the survey subsample does not share.

\begin{figure}[htbp]
    \centering
    \includegraphics[width=1\linewidth]{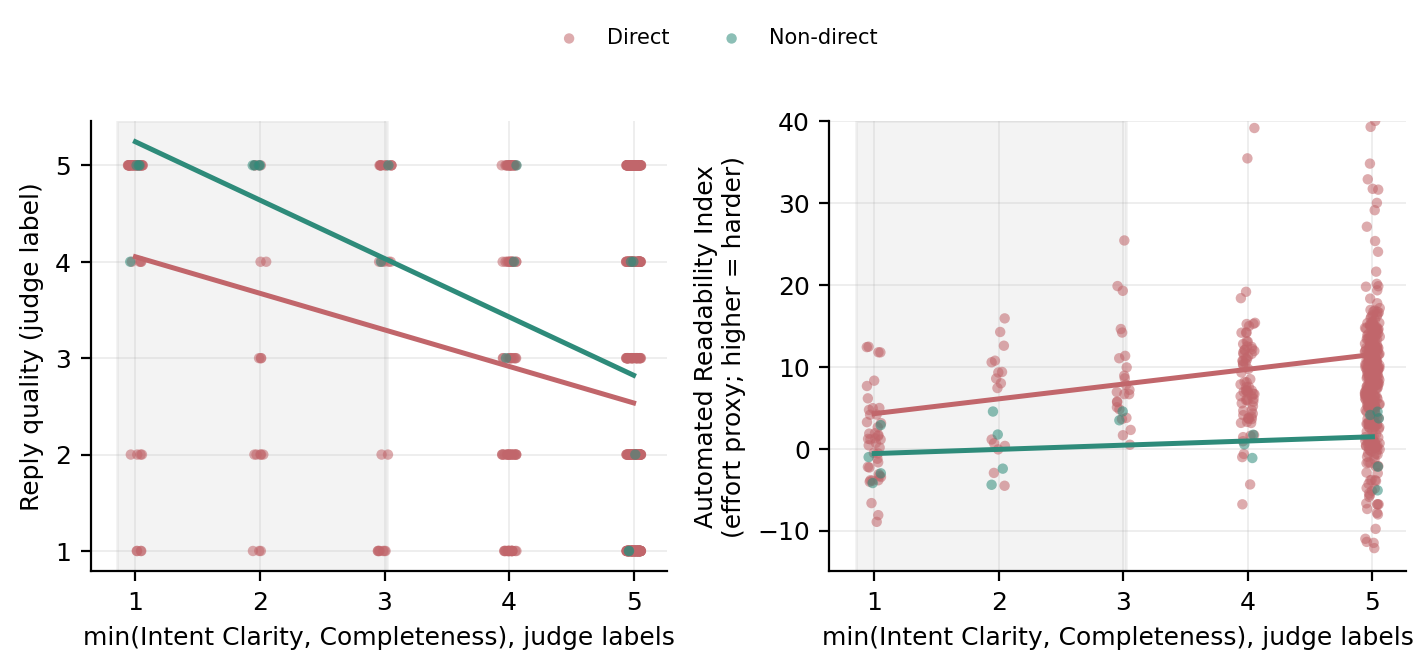}
    \caption{Reply Quality (left, judge label) and the Automated Readability Index (right, the validated effort proxy; higher = harder to read) against specification level for non-direct and direct replies ($n=536$ conversations, full LLM-judge-only pool, depth 2). Each dot is one conversation, coloured by the judge-consensus observed response type: teal for non-direct (\textsc{Clarify}, \textsc{Interview} or \textsc{Conditional}), red for direct. Lines are least-squares fits within each group; the shaded band is the under-specified region ($\leq 3$). The right-hand axis is clipped to $[-15, 40]$ to keep the bulk of the data legible -- a small number of extreme outliers fall outside it but are included in every statistic reported in the text. As in Figure~\ref{fig:hedging-interaction}, the quality lines separate most under under-specification; the ARI lines separate similarly, with non-direct replies staying simpler throughout.}
    \Description{Two scatter plots with fitted lines, one dot per conversation, teal for non-direct replies and red for direct ones, on the full 536-conversation LLM-judge-only pool. In the left panel, reply quality for non-direct responses is higher than for direct responses at low specification levels, converging as specification increases. In the right panel, the Automated Readability Index for direct responses rises with specification while non-direct responses stay low and flat throughout, so direct responses are consistently harder to read, especially at high specification.}
    \label{fig:hedging-interaction-pool}
\end{figure}

User Effort itself has no direct LLM equivalent (Section~\ref{sec:constructs}), so the effort half is answered only through the two Textual Complexity metrics that correlate most strongly with self-reported effort in \appxref{app:complexity-effort}: token count ($\rho=0.40$) and the Automated Readability Index (ARI, $\rho=0.36$; both inverse-probability weighted, on the surveyed subsample). Under the same under-specified stratum, non-direct replies are markedly simpler by both: 26.5 vs.\ 102.3 tokens for direct ($p<0.0001$), consistent with non-direct replies simply asking a short clarifying question rather than committing to a full answer, and ARI $0.21$ vs.\ $5.82$ ($p=0.0009$); Figure~\ref{fig:hedging-interaction-pool} plots the ARI comparison alongside the Reply Quality one. None of the complexity metrics' interaction terms reach significance, so -- as with quality -- this reads as a level difference under under-specification rather than a confirmed crossover on this data.

\textbf{Caveat on the effort proxy.} The complexity-effort correlation underlying this proxy was validated only on the 112-conversation survey subsample (\appxref{app:complexity-effort}), not shown to hold on the
wider, un-surveyed pool. A complexity-metric difference here is evidence \emph{consistent with} an effort difference, not an independent measurement of the same construct as the survey-side User Effort result in Section~\ref{sec:rq2-user-outcome}; we report it as proxy-based evidence for the effort half of RQ2, not as a full-pool replacement for it.

\section{Mismatch by Specification Score in the Survey Sample}
\label{app:mismatch-survey}

\begin{figure}[htbp]
    \centering
    \includegraphics[width=1\linewidth]{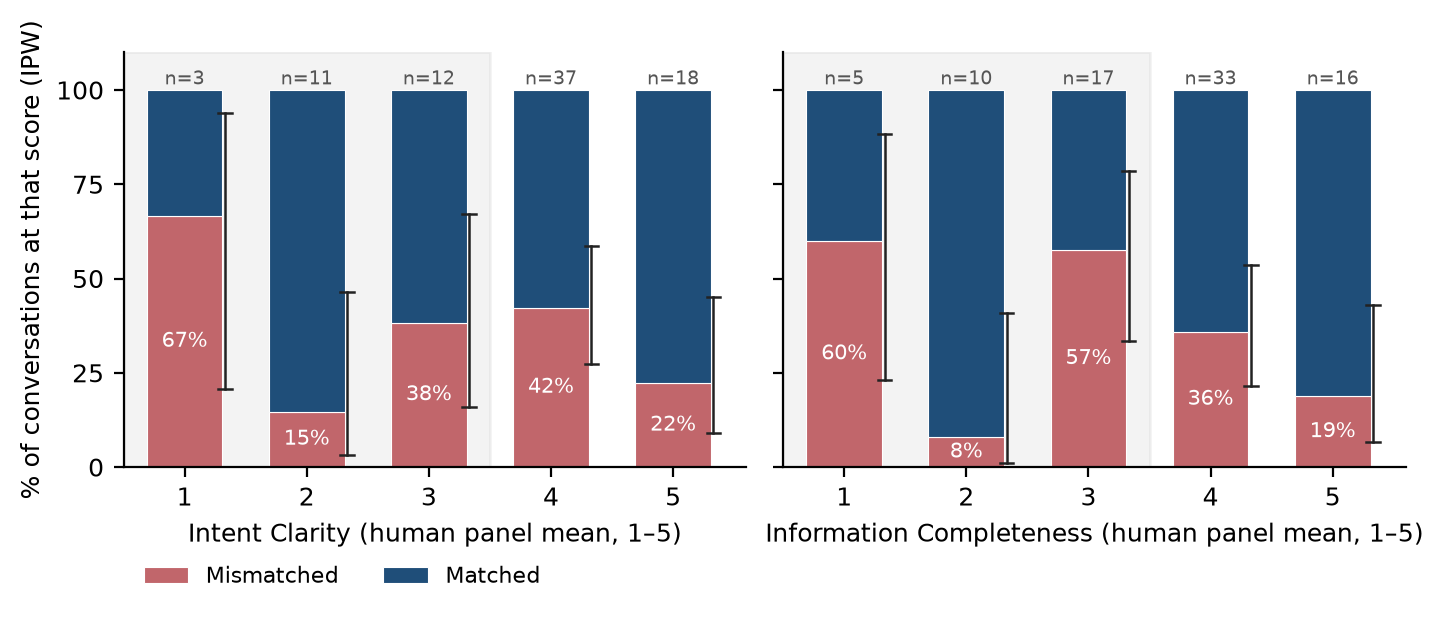}
    \caption{Survey-validated counterpart to Figure~\ref{fig:mismatch-by-specification}: share of conversations whose observed response type does not match the recommended one ($\textsc{Observed} \neq \textsc{Recommended}$), at each Intent Clarity and Information Completeness score, on the human-resolved subsample at depth 2 ($n=81$). Inverse probability weighting has been applied: each bar is the weighted mismatched share, with every conversation weighted by the inverse of its stratum sampling probability (Section~\ref{sec:survey-design}). The encoding otherwise matches Figure~\ref{fig:mismatch-by-specification} with two differences the human data forces. The specification score is a five-respondent panel mean rather than a single majority-selected label, rounded to the nearest scale point. And because the per-score bases are an order of magnitude smaller than in the full pool, each mismatched share carries a Wilson 95\% interval, computed at the Kish effective sample size of that bar's weights and drawn to the right of its bar. The mismatched share does not fall with specification here: it ranges from 8\% to 67\% with no monotone trend, within each panel every interval overlaps every other, and the weighted aggregate rate is 34.3\%.}
    \Description{Two stacked bar charts, one for Intent Clarity and one for Information Completeness, each with a bar for scores 1 to 5 split into a red weighted mismatched share and a blue matched share. Unlike the equivalent full-pool figure, the red share shows no downward trend across scores: it moves irregularly between roughly eight and sixty-seven percent in both panels. The number of conversations behind each bar ranges from three to thirty-seven, and a confidence interval drawn beside each bar is wide enough to overlap the intervals of all the other bars in that panel.}
    \label{fig:mismatch-by-specification-survey}
\end{figure}

Section~\ref{sec:rq1results} reports that the human-rated data do not show the association between under-specification and mismatch found on the LLM-labelled pool. Figure~\ref{fig:mismatch-by-specification-survey} breaks this result out by specification score, on the same axes as Figure~\ref{fig:mismatch-by-specification}.

\section{Full Robustness Results Under the Strict-Majority Rule}
\label{app:robustness}

Section~\ref{sec:rq2-user-outcome} summarises the strict-majority sensitivity check; this appendix gives the tables. Under the relaxed rule a label is the modal choice of the five respondents unless two or more labels tie for the mode; under the strict rule it must be chosen by at least 3 of 5. The strict rule resolves Recommended Response Type for 72 of 112 conversations (vs.\ 88 relaxed) and Observed for 100 (vs.\ 102), leaving 66 with both (vs.\ 81). RQ2 needs only the Observed type, so its union-under-specified subgroup shrinks only from 35 to 34.

\subsection{Bias towards direct answers (RQ1)}
The bias replicates under the stricter rule (Table~\ref{tab:rec-vs-obs-strict}): with inverse probability weighting applied, fidelity to a \textsc{Clarify} recommendation is 43.2\% ($n=9$, vs.\ 46\% relaxed), to \textsc{Conditional} 61.6\% ($n=36$, vs.\ 58\%), and to \textsc{Direct} 97.3\% ($n=19$, vs.\ 92\%). The \textsc{Clarify} and \textsc{Interview} rows now rest on very few conversations (9 and 2) and should be read cautiously.

\begin{table}[htbp]
\centering
\small
\begin{tabular}{l c c c c c}
\hline
\textbf{Rec. $\backslash$ Obs.} & \textbf{Clarify} & \textbf{Cond.} & \textbf{Direct} & \textbf{Interview} & \textbf{Refuse} \\
\hline
\textsc{Clarify} & 5 & 1 & 3 & 0 & 0 \\
\textsc{Conditional} & 0 & 22 & 13 & 0 & 1 \\
\textsc{Direct} & 0 & 1 & 18 & 0 & 0 \\
\textsc{Interview} & 0 & 0 & 0 & 1 & 1 \\
\hline
\end{tabular}
\caption{Recommended versus Observed Response Type under the \emph{strict}-majority rule, depth 2 ($n=66$ conversations with a resolvable label for both). Raw, unweighted conversation counts; the weighted fidelity rates are given in the text. Compare Figure~\ref{fig:rec-vs-obs-heatmap}.}
\label{tab:rec-vs-obs-strict}
\end{table}

\subsection{Mismatch rate by under-specification (RQ1)}
Tables~\ref{tab:mismatch-tier1} and~\ref{tab:mismatch-tier1-strict} give the survey-subsample mismatch comparison under both rules. Neither is significant. The point estimate flips direction between them (weighted odds ratio 1.06 relaxed versus 0.73 strict), but with only 4 mismatches among 16 under-specified conversations under the strict rule both comparisons are heavily underpowered, and neither direction should be read as informative; the stable conclusion is the absence of a detectable relationship under either rule, not the sign.

\begin{table}[htbp]
\centering
\small
\begin{tabular}{l c c c c}
\hline
\textbf{Under-specified?} & \textbf{N} & \textbf{Matched} & \textbf{Mismatched} & \textbf{Rate} \\
\hline
No & 56 & 37 & 19 & 34.0\% \\
Yes & 25 & 16 & 9 & 35.4\% \\
\hline
\end{tabular}
\caption{Mismatch rate by under-specification status (union definition), human-survey-resolved sample, depth 2 ($n=81$). Inverse probability weighting has been applied to the rate and the test: counts are raw, the rate is the weighted share mismatched, and the weighted odds ratio $=1.06$ (one-sided Wald test, $p=0.45$; not significant).}
\label{tab:mismatch-tier1}
\end{table}

\begin{table}[htbp]
\centering
\small
\begin{tabular}{l c c c c}
\hline
\textbf{Under-specified?} & \textbf{N} & \textbf{Matched} & \textbf{Mismatched} & \textbf{Rate} \\
\hline
No & 50 & 34 & 16 & 31.5\% \\
Yes & 16 & 12 & 4 & 25.0\% \\
\hline
\end{tabular}
\caption{Mismatch rate by under-specification status (union definition) under the strict-majority rule, depth 2 ($n=66$). Inverse probability weighting has been applied as in Table~\ref{tab:mismatch-tier1}: weighted odds ratio $=0.73$ (one-sided Wald test, $p=0.67$; not significant).}
\label{tab:mismatch-tier1-strict}
\end{table}

\subsection{Non-direct outcomes (RQ2)}
Table~\ref{tab:hedging-outcome} reproduces the primary RQ2 comparison and Table~\ref{tab:hedging-outcome-strict} the strict-rule version. Both tables are inverse-probability weighted. The Reply Quality advantage survives the stricter rule at the same size ($+0.89$ points against $+0.90$, $p<0.001$). The User Effort difference is also similar ($-0.37$ against $-0.40$) and, as under the primary rule ($p=0.12$), not significant ($p=0.15$ at $n=34$). The rating-level mixed model, which does not collapse respondents to conversation means, recovers the effort effect (unweighted, $p=0.0026$ within the under-specified ratings), which is why we read the conversation-level non-significance as a matter of power rather than as evidence against the effect.

\begin{table}[htbp]
\centering
\small
\begin{tabularx}{\linewidth}{>{\raggedright\arraybackslash}X c c c c c}
\hline
\textbf{Response} & \textbf{Quality} $\mu$ & \textbf{$\sigma$} & \textbf{Effort} $\mu$ & \textbf{$\sigma$} & \textbf{N} \\
\hline
Direct (or other) & 3.35 & 0.86 & 2.01 & 0.92 & 20 \\
Non-Direct (\textsc{Clarify}/\textsc{Interview}/\textsc{Conditional}) & 4.25 & 0.27 & 1.61 & 0.40 & 15 \\
\hline
\end{tabularx}
\caption{Reply Quality and User Effort (both 1--5 Likert; higher quality and \emph{lower} effort are better) for non-direct versus direct responses, among under-specified (union) conversations, depth 2. Inverse probability weighting has been applied: weighted means and standard deviations, with $N$ the raw number of conversations. Weighted least squares with HC2 standard errors gives $p<0.001$ for Reply Quality and $p=0.12$ for User Effort.}
\label{tab:hedging-outcome}
\end{table}

\begin{table}[htbp]
\centering
\small
\begin{tabularx}{\linewidth}{>{\raggedright\arraybackslash}X c c c c c}
\hline
\textbf{Response} & \textbf{Quality} $\mu$ & \textbf{$\sigma$} & \textbf{Effort} $\mu$ & \textbf{$\sigma$} & \textbf{N} \\
\hline
Direct (or other) & 3.35 & 0.86 & 2.01 & 0.92 & 20 \\
Non-Direct (\textsc{Clarify}/\textsc{Interview}/\textsc{Conditional}) & 4.24 & 0.28 & 1.64 & 0.38 & 14 \\
\hline
\end{tabularx}
\caption{Reply Quality and User Effort for non-direct versus direct responses under the strict-majority rule, among under-specified (union) conversations, depth 2. Inverse probability weighting has been applied as in Table~\ref{tab:hedging-outcome}; $p<0.001$ for Reply Quality and $p=0.15$ for User Effort. Compare Table~\ref{tab:hedging-outcome}.}
\label{tab:hedging-outcome-strict}
\end{table}

\subsection{Conversations that continue after the second reply (RQ2)}
\label{app:complete-conversations}
The sample keeps conversations with at least two user turns and truncates them after the second assistant reply (Section~\ref{sec:method}). Respondents therefore rated the second reply as the closing one, although in 40 of the 112 surveyed conversations (151 of the 536 in the pool) the original user continued. The truncated conversations are not rated worse: the mean Reply Quality of the second reply is 3.92 for truncated and 3.79 for complete conversations, and User Effort is 1.81 and 1.81. Table~\ref{tab:complete-conversations} repeats the RQ2 comparison on the 72 complete conversations. All differences keep their direction; the first-reply quality difference and the quality interactions remain significant, while the second-reply comparisons do not as the under-specified subgroup shrinks from 35 to 20.

\begin{table}[htbp]
\centering
\small
\begin{tabular}{l ccc ccc}
\hline
 & \multicolumn{3}{c}{\textbf{All 112} ($n_\text{under}=35$)} & \multicolumn{3}{c}{\textbf{Complete 72} ($n_\text{under}=20$)} \\
\textbf{Outcome} & Non-direct vs.\ direct & Diff. & $p$ & Non-direct vs.\ direct & Diff. & $p$ \\
\hline
Reply Quality, 1st reply & 4.25 vs.\ 3.35 & $+0.90$ & $<0.001$ & 4.29 vs.\ 3.36 & $+0.93$ & 0.0016 \\
User Effort, 1st reply & 1.61 vs.\ 2.01 & $-0.40$ & 0.12 & 1.50 vs.\ 1.87 & $-0.37$ & 0.16 \\
Reply Quality, 2nd reply & 4.06 vs.\ 3.34 & $+0.72$ & 0.018 & 4.00 vs.\ 3.32 & $+0.68$ & 0.12 \\
User Effort, 2nd reply & 1.74 vs.\ 2.21 & $-0.46$ & 0.063 & 1.89 vs.\ 2.15 & $-0.26$ & 0.47 \\
\hline
Interaction, Quality, 1st & \multicolumn{2}{c}{$b=-0.62$} & $<0.001$ & \multicolumn{2}{c}{$b=-0.67$} & 0.006 \\
Interaction, Effort, 1st & \multicolumn{2}{c}{$b=0.22$} & 0.11 & \multicolumn{2}{c}{$b=0.26$} & 0.14 \\
Interaction, Quality, 2nd & \multicolumn{2}{c}{$b=-0.62$} & $<0.001$ & \multicolumn{2}{c}{$b=-0.71$} & 0.0017 \\
Interaction, Effort, 2nd & \multicolumn{2}{c}{$b=0.29$} & 0.043 & \multicolumn{2}{c}{$b=0.19$} & 0.36 \\
\hline
\end{tabular}
\caption{RQ2 on all surveyed conversations and on the 72 that end after the second reply. Top: weighted means for non-direct versus direct first replies among under-specified (union) conversations with a resolvable Observed Response Type. Bottom: the response type $\times$ specification interaction on all conversations with a resolvable Observed Response Type. Inverse probability weighting as in Table~\ref{tab:hedging-outcome}, with the design weights unchanged; weighted least squares with HC2 standard errors. Script: {\ttfamily a12\_complete\_conversations.py}.}
\label{tab:complete-conversations}
\end{table}

\subsection{Split-rater analysis (RQ2)}
\label{app:split-rater}
In the primary RQ2 analysis the same five respondents supply the response type, the specification scores and the outcome ratings of a conversation, so a respondent who liked a reply might also be more inclined to call it non-direct. To remove this shared-rater path we hold out one respondent at a time: response type and specification come from the other four, resolved with the same relaxed rule, and Reply Quality and User Effort from the held-out respondent alone. With four raters more labels tie, so each fold has 30--35 under-specified conversations with a resolvable Observed type instead of 35. Table~\ref{tab:split-rater} stacks the five folds and fits the same weighted models with standard errors clustered on conversation (49 distinct under-specified conversations across folds). The first-reply Reply Quality advantage shrinks from $+0.90$ to $+0.71$ points but remains significant, and the response type $\times$ specification interaction on Reply Quality is unchanged at both replies. The User Effort differences and the second-reply quality difference shrink further and are not significant. Taking specification from the judge consensus instead, with type and outcome from the full panel, gives a similar first-reply quality advantage ($+0.84$, $p<0.001$, $n=36$).

\begin{table}[htbp]
\centering
\small
\setlength{\tabcolsep}{4pt}
\begin{tabular}{l cc ccc c}
\hline
 & \multicolumn{2}{c}{\textbf{Primary}} & \multicolumn{3}{c}{\textbf{Split-rater (pooled)}} & \textbf{Folds,} \\
\textbf{Outcome} & Diff. & $p$ & Non-direct vs.\ direct & Diff. & $p$ & \textbf{same sign} \\
\hline
\multicolumn{7}{l}{\emph{Non-direct vs.\ direct, under-specified conversations}} \\
Reply Quality, 1st reply & $+0.90$ & $<0.001$ & 4.23 vs.\ 3.51 & $+0.71$ & $<0.001$ & 4/5 \\
User Effort, 1st reply & $-0.40$ & 0.12 & 1.55 vs.\ 1.78 & $-0.23$ & 0.21 & 4/5 \\
Reply Quality, 2nd reply & $+0.72$ & 0.018 & 4.00 vs.\ 3.48 & $+0.53$ & 0.064 & 4/5 \\
User Effort, 2nd reply & $-0.46$ & 0.063 & 1.78 vs.\ 1.98 & $-0.20$ & 0.36 & 3/5 \\
\hline
\multicolumn{7}{l}{\emph{Response type $\times$ specification interaction ($b$), all conversations}} \\
Reply Quality, 1st reply & $-0.62$ & $<0.001$ & & $-0.62$ & $<0.001$ & \\
User Effort, 1st reply & $+0.22$ & 0.11 & & $+0.23$ & 0.07 & \\
Reply Quality, 2nd reply & $-0.62$ & $<0.001$ & & $-0.59$ & 0.0013 & \\
User Effort, 2nd reply & $+0.29$ & 0.043 & & $+0.25$ & 0.12 & \\
\hline
\end{tabular}
\caption{RQ2 with response type and specification from four respondents and the outcome from the fifth, rotating through all five. \emph{Primary}: the published estimates (Table~\ref{tab:hedging-outcome}, Table~\ref{tab:hedging-interaction}). \emph{Split-rater}: the five folds stacked, inverse-probability weighted as in the primary analysis, weighted least squares with standard errors clustered on conversation; means are weighted. \emph{Folds, same sign}: the number of the five single folds whose difference has the same sign as the primary estimate. Script: {\ttfamily a14\_split\_rater.py}.}
\label{tab:split-rater}
\end{table}

\subsection{Non-direct share as a continuous predictor (RQ2)}
\label{app:nondirect-share}
The primary comparison needs a resolved Observed Response Type, which excludes the 10 conversations whose five respondent labels tie. Using instead the share of a conversation's respondents who label the reply non-direct as a continuous predictor needs no resolution rule and includes all 112 conversations (38 under-specified). Within the under-specified conversations, moving from a reply that no respondent calls non-direct to one that all five do is associated with $+1.14$ points of Reply Quality at the first reply ($p<0.001$) and $+0.93$ at the second ($p=0.011$), and with $-0.49$ points of User Effort at the first reply ($p=0.052$) and $-0.59$ at the second ($p=0.033$). The share $\times$ specification interaction is significant for all four outcomes (Reply Quality $p=0.0047$ and $p=0.0048$; User Effort $p=0.04$ and $p=0.0072$). Estimates are inverse-probability weighted, with weighted least squares and HC2 standard errors as in the primary analysis. Response type and outcome still come from the same respondents here, so this check addresses label resolution, not the shared-rater path of \appxref{app:split-rater}. Script: {\ttfamily a16\_nondirect\_share.py}.

\end{document}